\documentclass[11pt]{article}
\usepackage[preprint]{acl}
\usepackage{times}
\usepackage{latexsym}
\usepackage[T1]{fontenc}
\usepackage[utf8]{inputenc}
\usepackage{microtype}
\usepackage{inconsolata}
\usepackage{booktabs}
\usepackage{array}
\usepackage{multirow}
\usepackage{amsmath}
\usepackage{xspace}
\usepackage{xcolor}
\usepackage{graphicx}
\usepackage{tikz}
\usepackage{float}

\newsavebox{\tabbox}
\newcommand{\fittab}[1]{\sbox{\tabbox}{#1}\ifdim\wd\tabbox>\linewidth\typeout{FITTAB \the\wd\tabbox\space of \the\linewidth}\resizebox{\linewidth}{!}{\usebox{\tabbox}}\else\usebox{\tabbox}\fi}
\newcommand{\sig}{$^{*}$}
\newcommand{\mi}{$-$}

\title{Put the Gold Labels on the Shortcut-Breaking Data:\\
Label Allocation for Robust Distillation from LLM Teachers}

\author{Seunghui Jwa\textsuperscript{1} \quad Minsu Oh\textsuperscript{1} \quad Chanjun Park\textsuperscript{2,}\thanks{~Corresponding authors.} \quad Yeo-Chan Yoon\textsuperscript{1,}\footnotemark[1] \\
  \textnormal{\textsuperscript{1}Department of Artificial Intelligence, Jeju National University} \\
  \textnormal{\textsuperscript{2}School of Software, Soongsil University}}

\makeatletter\g@addto@macro\UrlBreaks{\do\-}\makeatother
\begin{document}
\maketitle

\begin{abstract}
Small classifiers are distilled from a large language model teacher's labels and made robust by adding training pairs
that break a shortcut, a surface cue that often points to the right label but can mislead models that ignore meaning. The out-of-distribution gain of these added pairs
is partly lost through the teacher's labels on them: over three sentence-pair tasks and five teachers, it is smaller than under human (gold) labels in 13 of 15 cases. The loss is tied to which pairs the teacher labels, not
only how often it errs: gold labels on the added pairs restore the gain, gold labels on the original pairs (the base) do
not, and equally many teacher errors cost more on the added pairs. For out-of-distribution accuracy, human labels should go to the added pairs, not where the teacher is least confident. This rule, Gold-on-Added (GoA), significantly
beats plain distillation and the reverse allocation in all seven teacher--task combinations and is ahead of or equivalent
to uncertainty allocation, which is more accurate in-distribution. If an auxiliary classifier labels the
remaining pairs, an eighth of the gold labels, split over both sets, averages within .01 of all-gold in-distribution accuracy and exceeds its out-of-distribution accuracy.
\end{abstract}

\section{Introduction}
\label{sec:intro}
Large language models (LLMs) can label many sentence-pair tasks zero-shot, but calling them for every input is slow and
costly. A common alternative is knowledge distillation (KD): the LLM, the \emph{teacher}, labels unlabelled pairs once, and a small classifier, the \emph{student}, is trained on these labels
\citep{wang-etal-2021-want,hinton2015distilling}. Such students are cheap: TinyBERT-4L \citep{jiao-etal-2020-tinybert},
a four-layer compressed BERT encoder \citep{devlin-etal-2019-bert}, needs about 4\,ms per pair on one CPU
thread. Classifiers trained on sentence-pair tasks, however, often rely on \emph{shortcuts}, surface cues that often point to the right label but can mislead a model that ignores the meaning \citep{geirhos2020shortcut}. Suppose the task is to decide whether two sentences have the same meaning. Sentences with the same meaning often share many words, so a classifier can get many training pairs right by checking only the shared words, without comparing the meanings. This shortcut fails on ``flights from New York to Florida'' and ``flights from Florida to New York'', which have the same words but different meanings \citep{zhang-etal-2019-paws}. Such
reliance is measured on challenge test sets, which we call \emph{probes}, built so that the shortcut gives the wrong
answer: HANS for natural language inference (NLI) \citep{mccoy-etal-2019-right}, PAWS for paraphrase identification \citep{zhang-etal-2019-paws} and
Symmetric FEVER for fact verification \citep{schuster-etal-2019-towards}. Probes and usual training pairs come from different datasets, so we call probe accuracy \emph{out-of-distribution (OOD) accuracy}.

A standard remedy is to add training pairs that break the shortcut. Existing datasets of such pairs, such as WANLI
\citep{liu-etal-2022-wanli}, PAWS and VitaminC \citep{schuster-etal-2021-get}, were built and evaluated with human
(\emph{gold}) labels. We use these datasets but ask a different question: when an LLM teacher labels the training data and humans can label only part of it, \emph{which pairs should humans label}? We call the training pairs of the original task the
\emph{base} and the shortcut-breaking pairs the \emph{added pairs}. Letting the teacher label everything
is cheapest, but we find that it loses much of the benefit: with five teachers and three tasks, the student receives
less of the OOD gain of the added pairs, measured against as many further base pairs, under teacher than under gold
labels in 13 of 15 teacher--task cases, significantly in 12 (\S\ref{sec:transmit}). Human labels on everything restore the gain but double the annotation cost.

\begin{figure*}[t]
\centering
\resizebox{\textwidth}{!}{\begin{tikzpicture}[font=\footnotesize, >=latex,
  gold/.style={draw, fill=orange!35, minimum width=1.05cm, minimum height=.40cm},
  teach/.style={draw, fill=blue!18, minimum width=1.05cm, minimum height=.40cm},
  err/.style={text=red!75!black, font=\scriptsize\bfseries, inner sep=0pt},
  ptitle/.style={font=\small\bfseries, anchor=west},
  rlab/.style={anchor=east, font=\scriptsize, align=right},
  chead/.style={font=\scriptsize\itshape},
  res/.style={draw, rounded corners=2pt, fill=gray!8, align=left, font=\scriptsize, inner sep=3pt, anchor=north west}]

\node[gold, minimum width=.32cm, minimum height=.22cm] (lg) at (4.6,3.0) {};
\node[anchor=west, font=\scriptsize] at (lg.east) {gold (human) labels};
\node[teach, minimum width=.32cm, minimum height=.22cm] (lt) at (7.4,3.0) {};
\node[anchor=west, font=\scriptsize] at (lt.east) {LLM-teacher labels};
\node[err] (lx) at (10.35,3.0) {$\times$};
\node[anchor=west, font=\scriptsize] at (lx.east) {teacher error};
\node[anchor=west, font=\scriptsize] at (11.9,3.0) {28k training pairs: 14k base + 14k added};

\node[ptitle] at (-0.1,2.6) {(a) Teacher labels lose the gain};
\node[chead] at (1.35,2.12) {base};
\node[chead] at (2.45,2.12) {added};
\node[rlab] at (0.75,1.6) {gold};
\node[gold] at (1.35,1.6) {}; \node[gold] at (2.45,1.6) {};
\draw[->] (3.05,1.6) -- (3.45,1.6);
\node[anchor=west, font=\scriptsize, align=left] at (3.45,1.6) {student gets\\[-1pt]the \textbf{full} gain};
\node[rlab] at (0.75,0.85) {teacher};
\node[teach] at (1.35,0.85) {}; \node[teach] at (2.45,0.85) {};
\node[err] at (1.35,0.85) {$\times$};
\foreach \x in {2.12,2.34,2.56,2.78} \node[err] at (\x,0.85) {$\times$};
\draw[->] (3.05,0.85) -- (3.45,0.85);
\node[anchor=west, font=\scriptsize, align=left] at (3.45,0.85) {part of the\\[-1pt]gain is \textbf{lost}};
\node[font=\scriptsize, align=center] at (1.9,0.25) {the teacher errs more on the added pairs\\(.09--.27 lower accuracy in NLI and fact)};
\node[res, text width=5.0cm] at (-0.1,-0.2) {OOD gain of the added pairs is smaller under teacher than under gold labels in \textbf{13 of 15} teacher--task cases (12 significant).};

\begin{scope}[xshift=5.6cm]
\node[ptitle] at (-0.1,2.6) {(b) The loss sits on the added pairs};
\node[chead] at (1.8,2.12) {base};
\node[chead] at (2.9,2.12) {added};
\node[rlab] at (1.2,1.6) {gold on added};
\node[teach] at (1.8,1.6) {}; \node[gold] at (2.9,1.6) {};
\node[anchor=west, font=\scriptsize] at (3.47,1.6) {\textbf{.90--1.60} of the gain};
\node[rlab] at (1.2,1.08) {gold on base};
\node[gold] at (1.8,1.08) {}; \node[teach] at (2.9,1.08) {};
\node[anchor=west, font=\scriptsize] at (3.47,1.08) {.20--.73 of the gain};
\draw[gray!70] (-0.1,0.72) -- (5.3,0.72);
\node[anchor=west, font=\scriptsize] at (-0.1,0.52) {all gold, then the same number of teacher errors injected into};
\node[rlab] at (1.2,0.05) {added};
\node[gold] at (1.8,0.05) {}; \node[gold] at (2.9,0.05) {};
\foreach \x in {2.6,2.8,3.0,3.2} \node[err] at (\x,0.05) {$\times$};
\node[anchor=west, font=\scriptsize] at (3.47,0.05) {OOD accuracy drops};
\node[rlab] at (1.2,-0.45) {base};
\node[gold] at (1.8,-0.45) {}; \node[gold] at (2.9,-0.45) {};
\foreach \x in {1.5,1.7,1.9,2.1} \node[err] at (\x,-0.45) {$\times$};
\node[anchor=west, font=\scriptsize] at (3.47,-0.45) {no significant drop\textsuperscript{\dag}};
\node[res, text width=5.35cm] at (-0.1,-0.78) {Same number of errors: OOD accuracy drops \textbf{.010--.195} more on the added pairs, in \textbf{7 of 7} combinations (all significant). $^{\dagger}$Para., Qwen-7B: a rise of .111.};
\end{scope}

\begin{scope}[xshift=11.65cm]
\node[ptitle] at (-0.1,2.6) {(c) Gold-on-Added (GoA)};
\node[chead] at (1.95,2.12) {base};
\node[chead] at (3.05,2.12) {added};
\node[rlab, align=right] at (1.35,1.6) {uncertainty\\[-1pt]allocation};
\node[teach] at (1.95,1.6) {}; \node[teach] at (3.05,1.6) {};
\foreach \x in {1.55,1.8,2.15,2.75,2.95,3.2,3.4} \fill[orange!60, draw=black, line width=.2pt] (\x-.05,1.42) rectangle (\x+.05,1.78);
\node[rlab] at (1.35,1.08) {reverse};
\node[gold] at (1.95,1.08) {}; \node[teach] at (3.05,1.08) {};
\node[rlab, font=\scriptsize\bfseries] at (1.35,0.56) {GoA};
\node[teach] at (1.95,0.56) {}; \node[gold, line width=1.3pt] at (3.05,0.56) {};
\node[font=\scriptsize, align=center] at (2.5,0.08) {each uses 14k gold labels; uncertainty allocation\\puts them on the least confident pairs};
\node[res, text width=5.35cm] at (-0.1,-0.25) {GoA beats plain KD (not shown) and reverse in \textbf{7 of 7} combinations, is above uncertainty allocation in NLI and paraphrase (+.025 to +.096) and equivalent in fact verification, and keeps at least three quarters of the all-gold gain with half the gold labels.};
\end{scope}
\end{tikzpicture}}
\caption{Overview: (a) teacher labels lose part of the OOD gain of the added pairs (\S\ref{sec:transmit}); (b) the loss
is tied to the labels on the added pairs (Table~\ref{tab:cross}); (c) GoA puts the gold budget there (\S\ref{sec:cross}).
Fractions: share of the all-gold gain. Significance tests: \S\ref{sec:setup}.}
\label{fig:concept}
\end{figure*}
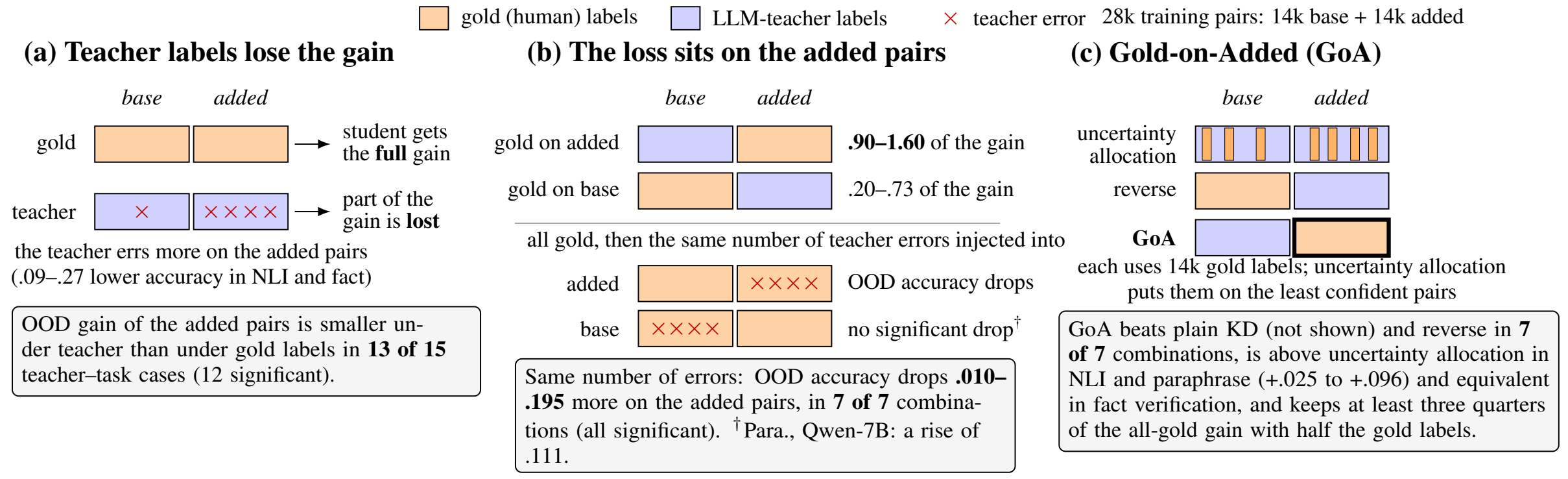

The usual answer is to buy human labels where the teacher is least confident,
as active annotation methods do \citep{li-etal-2023-coannotating,huang-etal-2024-selective-annotation}. However, a teacher that shares the shortcut is most likely to mislabel the added pairs, and the
lost gain is tied to its labels on them: gold labels there restore it, gold labels on the base do not, and when equally
many gold labels are replaced by the teacher's wrong labels, OOD accuracy falls more if the replaced labels are on the
added pairs than on the base. Teacher confidence ranks single pairs regardless of their source, so it does not target where the loss
arises. We therefore propose a simple rule, \textbf{Gold-on-Added (GoA)}: spend the human labelling budget on the added pairs and let the teacher label the base (\S\ref{sec:method}). For cases where only a small budget is available, we also propose \textbf{GoA+L}: humans label only some of the added pairs, and an \emph{auxiliary labeller}, a classifier trained on these pairs, labels the rest in place of the teacher. We compare GoA with plain KD (teacher labels only), the reverse allocation (gold base, teacher added), uncertainty allocation (gold labels where the teacher is least confident) and all-gold training at twice the budget (Figure~\ref{fig:concept}). Our contributions are:
\begin{enumerate}
\item \textbf{Where the gain of shortcut-breaking data is lost.} We measure the \emph{transmitted fraction}, the share
of the all-gold OOD gain that a student receives under teacher labels, for five teachers and three tasks. In the seven
teacher--task combinations where we compare allocations, gold labels on the added pairs alone restore the gain (.90 to 1.60 of the all-gold gain), gold labels on the base do not (.20
to .73), and teacher errors injected into all-gold training lower OOD accuracy by .010 to .195 more on the added pairs
than the same number on the base, significantly in all seven (Tables~\ref{tab:cross} and~\ref{tab:factorial}). 
\item \textbf{Allocation by data source rather than by confidence.} GoA beats plain KD and the reverse allocation
significantly in all seven combinations, is above uncertainty allocation in all four NLI and paraphrase combinations
(+.025 to +.096, significantly in three) and equivalent to it in fact verification, and keeps at least three quarters
of the all-gold gain with half the gold labels. It stays above the reverse allocation with other students, teachers, data and probes (\S\ref{sec:cross}).
\item \textbf{The same OOD accuracy with a quarter of the gold labels.} With 3.5k gold labels, GoA+L reaches the OOD accuracy of GoA with 14k (.736 and .732 on average) and is non-inferior to it in all six teacher--task cells tested (\S\ref{sec:cross}).
\item \textbf{When the rule pays.} With TinyBERT-4L, GoA's margin over plain KD is significant in all seven combinations and for two newer teachers, but not for a few-shot teacher in NLI and paraphrase, and plain KD is ahead in NLI for a thinking-mode teacher whose labels already break the shortcut (\S\ref{sec:cross}, \S\ref{sec:recs}).
\end{enumerate}

\section{Related Work}
\label{sec:related}
\paragraph{Allocating human labels alongside LLM labels.}
LLM labels can replace part of human annotation \citep{wang-etal-2021-want,gilardi2023chatgpt}, but classifiers trained on them match or fall short of those trained on human labels \citep{pangakis-wolken-2024-knowledge,lu2025feeding}. Methods that combine the two mostly decide \emph{per item} who labels it: they send humans the items likely to be mislabelled \citep{li-etal-2023-coannotating,huang-etal-2024-selective-annotation,wang2024human,gligoric-etal-2025-unconfident}, select distillation data by confidence \citep{li2024learning,baykal2023robust} or split a budget between annotating and distilling \citep{zhang2023interactive,kang-etal-2023-distill}. They choose items within one training pool, as our uncertainty allocation does, and so treat an error alike wherever it falls. GoA allocates by data source. Budgets are also allocated by subset in estimation with LLM labels \citep{zrnic2024active,fisch2024stratified} and, without an LLM teacher, in collecting data per subgroup \citep{rolf2021representation,tae2021slice}.
Closest to GoA, CounterAL \citep{deng-etal-2023-counterfactual} has annotators label factual--counterfactual pairs, and uncertainty sampling can pick examples that disambiguate the intended task \citep{tamkin2022active}; neither uses an LLM teacher. \citet{balashankar-etal-2023-improving} label generated counterfactuals with a classifier trained on a small human-labelled share, which we adapt in \S\ref{sec:cross}.

\paragraph{Distillation, label noise and shortcut-breaking data.}
Work on shortcut-breaking data, such as WANLI \citep{liu-etal-2022-wanli} and others \citep{kaushik2020learning,wu-etal-2022-generating,gardner-etal-2020-evaluating}, supplies the pairs and evaluates them with gold labels; we study who should label them. LLMs are themselves prone to shortcuts \citep{du2024shortcut,yuan-etal-2024-llms}, and distilled models are less robust OOD than the models they were compressed from \citep{du-etal-2023-robustness}. Students trained on LLM-generated counterfactuals gain less than from human-written ones \citep{chen-etal-2023-disco,sachdeva-etal-2024-catfood}, and PAWS training data relabelled by a zero-shot LLM generalise worse \citep{michail-etal-2025-paraphrasus}. These studies replace all labels at once; we treat base and added pairs separately. Distillation transfers the teacher's errors and biases \citep{lukasik2022teachers,ojha2023knowledge}, and label noise lowers accuracy \citep{natarajan2013learning,song2023learning}; we show that the cost of teacher errors depends on which data carry them. Training on a trusted subset with noisy labels on the rest \citep{hendrycks2018using,ren2018learning} is the setting GoA produces; we choose which data source to trust. Our transmitted fraction resembles the ``performance gap recovered'' of weak-to-strong generalisation \citep{burns2024weak}, but compares gains from the same added data under teacher and gold labels.

\section{Gold-on-Added}
\label{sec:method}
\paragraph{Problem.}
A practitioner has a base set $\mathcal{B}$ of unlabelled pairs of the target task, a set $\mathcal{A}$ of unlabelled
pairs built to break a shortcut, an LLM teacher that returns a soft label $p_T(y\mid x)$ for every pair, and a budget
for gold labels that covers one of the two sets ($|\mathcal{A}|=|\mathcal{B}|=14$k in our experiments). The goal is a
small student with high accuracy on an OOD probe that targets the shortcut; the probe is used neither for training nor
for checkpoint selection.

\paragraph{Rule.}
GoA spends the gold budget on $\mathcal{A}$ and lets the teacher label $\mathcal{B}$. The student minimises
cross-entropy against one-hot gold labels on $\mathcal{A}$ and against the teacher's soft labels on $\mathcal{B}$
\citep{hinton2015distilling}, summed over all pairs. Checkpoint selection needs no gold labels either: we keep the checkpoint that best matches the teacher's most probable
labels on 1k held-out base-task pairs. The labels on $\mathcal{A}$ are thus the only gold labels GoA uses. The rationale is that the added pairs carry the OOD gain and are the pairs a teacher that shares the shortcut is most likely to get wrong. With a budget for only part of $\mathcal{A}$, GoA+L trains the auxiliary labeller on $\mathcal{B}$ with teacher labels and then on the gold-labelled part, and uses its labels on the rest of $\mathcal{A}$.

\paragraph{Baselines.}
Under the same budget we compare (i) \emph{plain KD}, teacher labels on both sets; (ii) \emph{confidence filtering},
plain KD without the 7k added pairs with the lowest teacher confidence (its highest class probability); (iii) the
\emph{reverse} allocation, gold base + teacher added; and (iv) \emph{uncertainty allocation}, the selection principle
of active annotation methods: gold labels on the 15k least confident of the 30k pairs in the 16k base pool
(\S\ref{sec:setup}) and the added set, of which 14.0k to 14.4k fall in a seed's training data, close to the 14k
budget, and teacher labels on the rest. \emph{All gold}, with 28k gold labels, is the
reference. Uncertainty allocation, the reverse allocation and all gold select checkpoints on 1k gold-labelled validation pairs
beyond their training budget, whereas GoA, plain KD and confidence filtering select on teacher labels. All conditions use the same base and added
pairs (confidence filtering drops 7k of them) and training settings, and differ only in their labels.

\section{Experimental Setup}
\label{sec:setup}
\paragraph{Tasks and data.}
In NLI the base is the Multi-Genre NLI corpus (MNLI; \citealp{williams-etal-2018-broad}) and the added pairs are 14k pairs drawn from the WANLI training
set. In paraphrase
identification the base is QQP, Quora Question Pairs \citep{iyer2017quora,wang-etal-2018-glue}, and the added pairs
are 14k labelled training pairs of PAWS-Wiki. In fact verification the base is FEVER-NLI
\citep{thorne-etal-2018-fever,nie2019combining}, FEVER claims paired with retrieved evidence and labelled
\textsc{supports}, \textsc{refutes} or \textsc{not enough info} (NEI), and the added pairs are 14k training pairs of
VitaminC, claim--evidence pairs built from contrastive Wikipedia revisions \citep{schuster-etal-2021-get}. Per task we
draw a pool of 16k training pairs of the base task and a separate 2k in-distribution test set, taken from the matched
validation set for MNLI, the validation set for QQP and the FEVER-NLI training split outside the pool. For each seed, a
seeded permutation of the pool gives 1k validation pairs, the 14k base and 1k unused pairs. To measure the gain of the
added pairs at equal training size, each condition has a control that replaces its added pairs by a control set of 14k
further base-task training pairs from outside the pool, labelled as the condition labels the added pairs (gold for GoA
and all gold, teacher labels for plain KD and the reverse allocation); added and control sets are drawn once for all
seeds. All these datasets already come with human labels, which lets us simulate a labelling budget: a pair that an allocation gives to humans gets its label from the dataset, and every other pair gets the teacher's label.

\paragraph{Teachers and students.}
Five instruction-tuned LLMs label every pair zero-shot: Qwen2.5-3B/7B/14B-Instruct \citep{qwen2.5} and
Llama-3.1-8B/70B-Instruct \citep{llama3}, called Qwen-3B, Qwen-7B, Qwen-14B, Llama-8B and Llama-70B. Each prompt asks for one
answer token, and the normalised answer-token probabilities form the teacher's \emph{soft label} (prompts in
Appendix~\ref{app:repro}). A teacher's \emph{accuracy on the added pairs} is the share of the 14k added pairs on which
its most probable label is the gold label; always predicting the majority class would score .475 on WANLI, .561 on PAWS
and .499 on VitaminC. For the allocation comparison we use Qwen-7B and Llama-8B in all three tasks and, in fact
verification, also Llama-70B, the teacher most accurate on VitaminC: seven teacher--task combinations, which we also call
cells. The student is TinyBERT-4L (14.4M parameters), a cross-encoder that reads both texts as one input, trained for 8
epochs; we also use DistilBERT (66M; \citealp{sanh2019distilbert}) with the same training settings and Ettin-32M
\citep{weller2025seqvsseq}, a 32M-parameter encoder. The choice of the Llama prompts used 400 gold-labelled pool
pairs per task; plain KD uses no other gold labels.

\paragraph{Probes and scoring.}
NLI uses a balanced 6k subset of HANS (HANS-6k), the probe for the word-overlap shortcut that WANLI targets (a predicted neutral or
contradiction counts as non-entailment). Paraphrase
identification uses a random 4k sample of the PAWS-Wiki test set (majority class non-paraphrase, .554). Fact
verification uses the 1{,}416 unique \textsc{supports} and \textsc{refutes} pairs of Symmetric FEVER v0.1 and v0.2
(majority class .501). This probe has no NEI pair, so our main scoring is \emph{two-class}, the more probable of
\textsc{supports} and \textsc{refutes}; Appendix~\ref{app:fact3} reports three-class scoring. For agreement only, NLI
also uses the ANLI test rounds \citep{nie-etal-2020-adversarial} and a counterfactual set (CF) of 2{,}794 rule-edited MNLI validation pairs without gold labels. As the
paraphrase added pairs also come from PAWS-Wiki, we also score paraphrase on PAWS-QQP \citep{zhang-etal-2019-paws},
built from QQP questions.

\begin{table*}[t]
\centering\footnotesize
\setlength{\tabcolsep}{1.9pt}
\begin{tabular}{lcccccccccccc}
\toprule
& \multicolumn{4}{c}{NLI: HANS} & \multicolumn{4}{c}{Paraphrase: PAWS test} & \multicolumn{4}{c}{Fact: Symmetric FEVER} \\
\cmidrule(lr){2-5}\cmidrule(lr){6-9}\cmidrule(lr){10-13}
& teacher & student & & & teacher & student & & & teacher & student & & \\
Labels by & base/added & contr./added & gain & frac. & base/added & contr./added & gain & frac. & base/added & contr./added & gain & frac. \\
\midrule
\multicolumn{13}{l}{\emph{all pairs labelled by humans (all gold)}} \\
humans & -- & .509/.583 & +.074 & 1 & -- & .459/.641 & +.182 & 1 & -- & .748/.844 & +.096 & 1 \\
\midrule
\multicolumn{13}{l}{\emph{all pairs labelled by a teacher (plain KD)}} \\
Qwen-3B & .772/.532 & .527/.569 & +.042 & .57$^\dagger$ & .714/.739 & .458/.573 & +.115 & .63$^\dagger$ & .792/.596 & .746/.761 & +.015 & .16$^\dagger$ \\
Qwen-7B & .784/.694 & .520/.589 & +.069 & .94 & .713/.672 & .465/.537 & +.072 & .39$^\dagger$ & .838/.565 & .753/.792 & +.038 & .40$^\dagger$ \\
Qwen-14B & .839/.696 & .520/.615 & +.095 & 1.29 & .752/.811 & .454/.562 & +.108 & .59$^\dagger$ & .846/.620 & .759/.796 & +.037 & .39$^\dagger$ \\
Llama-8B & .698/.510 & .551/.562 & +.012 & .16$^\dagger$ & .764/.762 & .451/.588 & +.137 & .75$^\dagger$ & .795/.662 & .764/.798 & +.033 & .35$^\dagger$ \\
Llama-70B & .792/.664 & .522/.600 & +.078 & 1.06 & .804/.793 & .458/.584 & +.126 & .69$^\dagger$ & .842/.719 & .764/.805 & +.041 & .43$^\dagger$ \\
\bottomrule
\end{tabular}
\caption{What the added pairs bring, by label source. teacher: accuracy of the teacher's labels on the base/added pairs. student: OOD accuracy with the control/added pairs; gain: the difference; frac.: gain divided by the gain under human labels (transmitted fraction). $^\dagger$: gain significantly smaller than under human labels ($z$-test, Holm over five teachers). TinyBERT-4L, 10 seeds; NLI: Environment A, others: B.}
\label{tab:main}
\end{table*}

\paragraph{Metrics and statistics.}
A condition's \emph{gain} is its mean probe accuracy over seeds, scored against gold probe labels, minus that of
its control; the \emph{transmitted fraction} of a condition is its gain divided by the all-gold gain, so a fraction
below 1 means that part of the gain is lost and a fraction above 1 a larger gain than under all gold. \emph{Teacher
agreement} is the share of probe pairs on which the student predicts the teacher's most probable class. Seeds fix the
pool permutation, the head initialisation and the order of training pairs, so for a given seed all conditions train on
the same pairs; unless stated otherwise every condition has 10 seeds. $p$-values come from Welch $t$-tests over seeds,
two-sided unless marked one-sided; Holm correction is over the cells of one comparison, which each table or paragraph
names; \sig marks $p<.05$. A shortfall counts as significant when a two-sided $z$-test of the KD gain against the
all-gold gain over the four conditions involved (plain KD and all gold, each with the added pairs and with its control)
gives
$p<.05$ after Holm correction over the five teachers of a task; fractions carry 95\% seed-bootstrap intervals. A
condition is non-inferior to all gold if it keeps at least three quarters of the all-gold gain: with a margin $m$ of a
quarter of that gain, the lower end of the per-cell 90\% Welch interval of its difference to all gold in final accuracy, the probe accuracy itself
rather than the gain, must exceed $-m$ (one-sided $p<.05$). The same $m$ (.019 in NLI, .046 in paraphrase, .024 in fact verification) is used
against uncertainty allocation; two
conditions are equivalent when the whole 90\% interval of their difference lies within $\pm m$ (two one-sided tests).
Differences are computed from unrounded means.

\paragraph{Environments.}
Runs used Environment A (RTX A6000) or B (RTX PRO 6000), as each table states. Same-seed runs differ across the two, so we compare only within one.

\section{Where the Gain of the Added Pairs Is Lost}
\label{sec:transmit}

\paragraph{Teacher labels lose much of the gain.}
Table~\ref{tab:main} compares two students that share the same 14k base pairs and differ in the other 14k training pairs: these are either further base pairs (the control) or the added pairs. The difference in OOD accuracy between the two is the gain of the added pairs. In the first row humans label all pairs, and the gain is .074 on HANS, .182 on PAWS and .096 on Symmetric FEVER (column ``gain''), each significant. In the five rows below, one of the five teachers labels all pairs, and the gain is usually smaller. With Llama-8B in NLI, for example, it is only .012, or .16 of the gain under human labels (column ``frac.'').

Over all teachers and tasks, 13 of the 15 fractions are below 1, and the shortfall is significant in 12 (10 when PAWS is scored by balanced accuracy, Table~\ref{tab:bacc}). In paraphrase and fact verification every teacher loses a significant part of the gain; the students keep .39 to .75 and .16 to .43 of it. In NLI the loss depends on how accurately the teacher labels the added pairs. Llama-8B and Qwen-3B, which label only .51 and .53 of them correctly, pass on .16 and .57 of the gain, whereas the three more accurate teachers (.66 to .70) show no significant shortfall.

\begin{table*}[t]
\centering\footnotesize
\setlength{\tabcolsep}{1.7pt}
\begin{tabular}{llcccccccccc}
\toprule
& & \multicolumn{2}{c}{no gold labels} & \multicolumn{3}{c}{14k gold labels} & 28k gold & \multicolumn{4}{c}{GoA minus} \\
\cmidrule(lr){3-4}\cmidrule(lr){5-7}\cmidrule(lr){8-8}\cmidrule(lr){9-12}
Task and probe & Teacher & plain KD & filter & reverse & uncert. & GoA & all gold & plain KD & reverse & uncert. & all gold \\
\midrule
NLI: HANS & Llama-8B & .555 & .554 & .524 (.20) & .570 & \textbf{.601} (1.10) & .585 & +.046\sig & +.077\sig & +.031\sig & +.016 \\
 & Qwen-7B & .583 & .577 & .566 (.73) & .583 & \textbf{.608} (1.29) & .585 & +.025\sig & +.042\sig & +.025 & +.023\sig \\
\midrule
Para.: PAWS test & Qwen-7B & .537 & .550 & .543 (.48) & .656 & \textbf{.752} (1.60) & .641 & +.215\sig & +.208\sig & +.096\sig & +.111\sig \\
 & Llama-8B & .588 & .558 & .526 (.38) & .634 & \textbf{.728} (1.52) & .641 & +.140\sig & +.203\sig & +.095\sig & +.087\sig \\
\midrule
Para.: PAWS-QQP$^\ddagger$ & Qwen-7B & .465 & .464 & .488 ($-$.19) & .512 & \textbf{.556} (5.15) & .511 & +.091\sig & +.068\sig & +.044\sig & +.045\sig \\
 & Llama-8B & .511 & .494 & .504 (.63) & .510 & \textbf{.569} (4.07) & .511 & +.058\sig & +.065\sig & +.059\sig & +.058\sig \\
\midrule
Fact: Sym.\ FEVER & Qwen-7B & .792 & .776 & .790 (.43) & .838 & \textbf{.843} (1.00) & .844 & +.051\sig & +.052\sig & +.005 & $-$.002 \\
 & Llama-8B & .798 & .800 & .798 (.47) & \textbf{.834} & \textbf{.834} (.90) & .844 & +.036\sig & +.036\sig & .000 & $-$.011 \\
 & Llama-70B & .805 & .803 & .805 (.53) & \textbf{.846} & .843 (.93) & .844 & +.038\sig & +.038\sig & $-$.003 & $-$.001 \\
\bottomrule
\end{tabular}
\caption{Final OOD accuracy of the allocations (TinyBERT-4L, 10 seeds, Environment B). In parentheses: fraction of the all-gold gain. Bold: best with at most 14k gold labels. $^\ddagger$: balanced accuracy, Environment A. GoA's fractions on PAWS-QQP (5.15 and 4.07) are this large because the all-gold gain, their divisor, is only +.019. \sig: Welch $p<.05$, Holm over the seven cells of a column (PAWS-QQP: two).}
\label{tab:cross}
\end{table*}

\paragraph{The loss sits in the teacher labels on the added pairs.}
To see which labels cause the loss, we give gold labels to only one of the two sets and let the teacher label the other (Table~\ref{tab:cross}, fractions in parentheses). With gold labels on the added pairs only (GoA), students receive .90 to 1.60 of the all-gold gain; with gold labels on the base only (reverse), .20 to .73. Table~\ref{tab:factorial} (left) gives the effect of each set's labels. Gold labels on the added pairs raise OOD accuracy significantly in all seven combinations, whereas gold labels on the base never do and lower it significantly in NLI and paraphrase. One possible reason is that teachers err more on the added pairs: in NLI and fact verification all five are .09 to .27 less accurate there than on the base (Table~\ref{tab:main}).

\begin{table}[t]
\centering\footnotesize
\setlength{\tabcolsep}{1.7pt}
\begin{tabular}{llccccc}
\toprule
& & \multicolumn{2}{c}{gold labels on} & \multicolumn{3}{c}{$k$ teacher errors on} \\
\cmidrule(lr){3-4}\cmidrule(lr){5-7}
Task & Teacher & added & base & added & base & diff. \\
\midrule
NLI & Llama-8B & +.053\sig & $-$.024\sig & $-$.034\sig & +.007 & +.042\sig \\
 & Qwen-7B & +.022\sig & $-$.020\sig & $-$.013 & +.012 & +.025\sig \\
\midrule
Para. & Qwen-7B & +.156\sig & $-$.052\sig & $-$.084\sig & +.111\sig & +.195\sig \\
 & Llama-8B & +.128\sig & $-$.075\sig & $-$.082\sig & +.019 & +.101\sig \\
\midrule
Fact & Qwen-7B & +.052\sig & +.000 & $-$.017\sig & $-$.006 & +.010\sig \\
 & Llama-8B & +.041\sig & +.005 & $-$.035\sig & $-$.015 & +.020\sig \\
 & Llama-70B & +.039\sig & +.000 & $-$.024\sig & $-$.008 & +.016\sig \\
\bottomrule
\end{tabular}
\caption{Change in OOD accuracy. Left: gold instead of teacher labels on one set, averaged over both label sources of the other set (conditions of Table~\ref{tab:cross}). Right: $k$ teacher errors placed in one set of all-gold training (Environment A); diff.: base minus added. \sig: Welch $p<.05$, Holm over seven cells.}
\label{tab:factorial}
\end{table}

\paragraph{The location of the errors matters, not only their number.}
We therefore compare the same number of errors in the two places. Starting from all-gold training, we replace the gold labels of $k$ pairs by the teacher's wrong labels, either all among the added pairs or all among the base pairs. The number $k$ is the teacher's error count on the added pairs or on the base pairs, whichever is smaller; it lies between about 2{,}200 and 4{,}200, depending on teacher and task. If only the number of errors mattered, both placements would cost the same. Instead, errors on the added pairs cost more OOD accuracy in all seven combinations, by .010 to .195 (Table~\ref{tab:factorial}, right). They lower accuracy in all seven, significantly in six, whereas errors on the base never lower it significantly.

With Qwen-7B in paraphrase, errors on the base even raise accuracy (+.111). Nearly all of them are pairs with the same meaning that the teacher labels as different. Such labels may weaken the shortcut that the base teaches, namely that many shared words mean the same meaning. In balanced accuracy, which weights both classes equally, errors on the added pairs also cost more, by .246 with Qwen-7B and .102 with Llama-8B (Table~\ref{tab:factbal}). GoA also stays above the reverse allocation when the teacher is made as accurate on the added pairs as on the base (Table~\ref{tab:robust}, matched error rates).

\paragraph{Agreement with the teacher hides the loss.}
Distilled students are often judged by their agreement with the teacher \citep{stanton2021does}. Averaged over a task's probes (in NLI: HANS, CF and ANLI), agreement rises significantly with the added pairs for every teacher and task (Table~\ref{tab:agree}), even where the gain is lost. For Llama-8B in NLI agreement rises by .028 (Table~\ref{tab:agree}), although the HANS gain is only .012 against .074 under human labels (Table~\ref{tab:main}). Only gold labels on an OOD probe reveal the loss.

\section{Label Allocation Results}
\label{sec:cross}
\begin{table}[t]
\centering\footnotesize
\setlength{\tabcolsep}{2.3pt}
\begin{tabular}{llcccccc}
\toprule
& & & \multicolumn{3}{c}{existing methods} & \multicolumn{2}{c}{GoA with} \\
\cmidrule(lr){4-6}\cmidrule(lr){7-8}
Task & Teacher & GoA & GLC & DFR & PoE & GLC & PoE \\
\midrule

NLI & Llama-8B & .601 & .566$^\ast$ & .558$^\ast$ & .579$^\ast$ & .625$^\ast$ & .619 \\
 & Qwen-7B & .608 & .590$^\ast$ & .600 & .616 & .608 & .612 \\
\midrule
Para. & Qwen-7B & .752 & .579$^\ast$ & .524$^\ast$ & .514$^\ast$ & .713 & .670$^\ast$ \\
 & Llama-8B & .728 & .596$^\ast$ & .620$^\ast$ & .566$^\ast$ & .780$^\ast$ & .656 \\
\midrule
Fact & Qwen-7B & .843 & .828$^\ast$ & .823$^\ast$ & .817$^\ast$ & .843 & .852$^\ast$ \\
 & Llama-8B & .834 & .832 & .821 & .808$^\ast$ & .839 & .852$^\ast$ \\
 & Llama-70B & .843 & .831$^\ast$ & .818$^\ast$ & .825$^\ast$ & .842 & .852$^\ast$ \\
\midrule
Mean & & \textbf{.744} & .689 & .681 & .675 & .750 & .730 \\
\bottomrule
\end{tabular}
\caption{GoA against existing methods (final OOD accuracy, Environment B, 10 seeds). GLC and DFR use 14k gold labels like GoA; PoE debiases plain KD without gold labels. $^\ast$: differs from GoA (Welch $p<.05$, Holm over seven cells).}
\label{tab:otherfull}
\end{table}

\paragraph{GoA against the other allocations.}
Table~\ref{tab:cross} compares ways of spending the same 14k gold labels. GoA is significantly above plain KD (mean +.079) and the reverse allocation (by .036 to .208) in all seven combinations. Confidence filtering does not recover the gain. Uncertainty allocation, the principle of existing active annotation methods \citep{li-etal-2023-coannotating,huang-etal-2024-selective-annotation}, is the strongest baseline. GoA is above it in the four NLI and paraphrase cells (+.025 to +.096), significantly in three, and equivalent to it in fact verification, where uncertainty allocation itself puts 63 to 69\% of its gold labels on the added pairs (tests: Table~\ref{tab:ni}; shares: Appendix~\ref{app:cross}). Fixing its gold share per set does not close the gap: GoA is above it in all six cells tested, significantly in five (Table~\ref{tab:stratunc}). On PAWS-QQP, GoA is significantly above every alternative and all gold for both teachers.

\paragraph{GoA against existing methods for noisy or biased labels.}
Table~\ref{tab:otherfull} compares GoA with three published methods. Gold loss correction \citep[GLC;][]{hendrycks2018using} estimates the teacher's errors from gold labels, deep feature reweighting \citep[DFR;][]{kirichenko2023last} retrains the last layer on gold labels, and a product of experts \citep[PoE;][]{clark-etal-2019-dont} removes a known bias during training. GoA has the highest average OOD accuracy, .744 against .689, .681 and .675. It is above GLC and DFR, which use the same number of gold labels, in all seven cells (significantly in six and five) and above PoE in six, all significant. GoA can also be combined with GLC (.750) and PoE (.730).

\paragraph{GoA matches all-gold training with half the gold labels.}
The last column of Table~\ref{tab:cross} compares GoA, with 14k gold labels, to all gold, with 28k. In NLI GoA reaches .601 and .608 against .585, in paraphrase .752 and .728 against .641, and in fact verification .834 to .843 against .844. It is significantly above all gold in three cells and never significantly below. By the non-inferiority test of \S\ref{sec:setup}, GoA keeps at least three quarters of the all-gold gain in all seven cells and the reverse allocation in none (Table~\ref{tab:ni}).

\paragraph{Smaller budgets.}
With gold labels for only 1.75k, 3.5k or 7k pairs (Qwen-7B, Llama-8B; Env.\ A; 10 seeds) we compare two pairs of allocations at equal expected budget: \emph{random GoA}, gold labels on a random subset of
the added pairs, against random allocation over the base pool and the added pairs; and \emph{GoA-conf}, gold labels on
the added pairs where the teacher is least confident, against uncertainty allocation (Table~\ref{tab:budget}).
From 3.5k, both GoA variants are ahead in all six teacher--task cells: random GoA significantly in two and four, and GoA-conf, by +.015 and +.046 on average, in one and five (per teacher: Table~\ref{tab:budgetfull}).

\paragraph{A quarter of the budget with an auxiliary labeller.}
At these budgets the teacher still labels at least half of the added pairs. GoA+L (\S\ref{sec:method}) replaces its labels there by those of an auxiliary labeller, as \citet{balashankar-etal-2023-improving} do for generated counterfactuals: RoBERTa-large \citep{liu2019roberta}, trained with the gold-labelled pairs of random GoA. It is above random GoA in all six cells at every budget (significantly in four, six and two; Table~\ref{tab:budget}). With 3.5k gold labels it is non-inferior to 14k GoA in all six cells, with 1.75k in four and with 7k in five. The
location of the gold labels still matters: with the same labeller and budget, GoA+L ends on average above uncertainty allocation by +.074, +.052 and +.026 and above random allocation by +.022, +.014 and +.007 (1.75k, 3.5k and 7k; all but the last significant; Table~\ref{tab:labeller}).

\begin{table}[t]
\centering\footnotesize
\setlength{\tabcolsep}{5pt}
\begin{tabular}{lcccc}
\toprule
Gold labels & 1.75k & 3.5k & 7k & 14k \\
\midrule
\multicolumn{5}{l}{\emph{NLI: HANS} (plain KD .576, all gold .583)} \\
uncertainty & .571 & .576 & .573 & .581 \\
GoA, random & .579 & .587 & .594 & \textbf{.605} \\
GoA, least confident & .583 & .579 & .600 & \textbf{.605} \\
GoA+L & \textbf{.603} & \textbf{.617} & \textbf{.611} & \textbf{.605} \\
\midrule
\multicolumn{5}{l}{\emph{Paraphrase: PAWS test} (plain KD .555, all gold .631)} \\
uncertainty & .563 & .555 & .570 & .649 \\
GoA, random & .566 & .584 & .617 & \textbf{.750} \\
GoA, least confident & .571 & .590 & .672 & \textbf{.750} \\
GoA+L & \textbf{.750} & \textbf{.751} & \textbf{.741} & \textbf{.750} \\
\midrule
\multicolumn{5}{l}{\emph{Fact: Symmetric FEVER} (plain KD .793, all gold .848)} \\
uncertainty & .803 & .812 & .819 & .838 \\
GoA, random & .808 & .818 & .832 & \textbf{.841} \\
GoA, least confident & .808 & .817 & .829 & \textbf{.841} \\
GoA+L & \textbf{.828} & \textbf{.839} & \textbf{.839} & \textbf{.841} \\
\bottomrule
\end{tabular}
\caption{Final OOD accuracy by gold budget, mean over Qwen-7B and Llama-8B (Environment A, 10 seeds). GoA+L: random GoA with an auxiliary labeller. Bold: best per budget. At 14k humans label all added pairs, so the three GoA variants coincide.}
\label{tab:budget}
\end{table}

\begin{table}[t]
\centering\footnotesize
\setlength{\tabcolsep}{1.2pt}
\begin{tabular}{lccccccccc}
\toprule
& & \multicolumn{4}{c}{in-distribution} & \multicolumn{4}{c}{OOD} \\
\cmidrule(lr){3-6}\cmidrule(lr){7-10}
& gold & NLI & Para. & Fact & mean & NLI & Para. & Fact & mean \\
\midrule
plain KD & 0 & .695 & .715 & .796 & .735 & .576 & .555 & .793 & .641 \\
added only & 14k & .650 & .554 & .754 & .653 & .636 & .749 & .837 & .740 \\
GoA & 14k & .714 & .723 & .791 & .743 & .605 & .750 & .841 & .732 \\
reverse & 14k & .767 & .803 & .839 & .803 & .549 & .537 & .793 & .626 \\
uncert. & 14k & .766 & .795 & .825 & .796 & .581 & .649 & .838 & .689 \\
\midrule
GoA+L & 3.5k & .717 & .720 & .792 & .743 & .617 & .751 & .839 & .736 \\
Split+L & 3.5k & .762 & .792 & .835 & .796 & .599 & .690 & .840 & .710 \\
Split+L & 7k & .764 & .797 & .835 & .799 & .598 & .637 & .846 & .694 \\
\midrule
all gold & 28k & .769 & .804 & .831 & .801 & .583 & .631 & .848 & .687 \\
\bottomrule
\end{tabular}
\caption{In-distribution and OOD accuracy (setup of Table~\ref{tab:budget}). gold: number of gold labels; +L: an auxiliary labeller labels the other added pairs (GoA+L) or all other pairs (Split+L).}
\label{tab:idood}
\end{table}

\paragraph{Where the gold labels go decides which accuracy rises.}
Using the added pairs instead of 14k further base pairs costs .014 to .027 in in-distribution accuracy under gold labels and .001 to .035 under the five teachers' labels (Table~\ref{tab:id}). Table~\ref{tab:idood} compares the allocations. Gold labels on the added pairs raise OOD accuracy and gold labels on the base raise in-distribution accuracy. GoA keeps the in-distribution accuracy of plain KD (+.007 on average) at much higher OOD accuracy (+.091); uncertainty allocation, which spends a third to a half of its gold labels on the base, is .053 above GoA in-distribution and .043 below it OOD. Training on the gold-labelled added pairs alone matches GoA OOD but is far less accurate in-distribution, which is what the teacher-labelled base adds. When both accuracies matter, the gold labels can be split: \emph{Split+L} gives half of 3.5k gold labels to each set and lets the auxiliary labeller label all other pairs. It equals 14k uncertainty allocation in-distribution and is .021 above it OOD; against 28k gold labels it is .005 lower in-distribution and .022 higher OOD (six-cell averages; all but the first significant). 

\paragraph{Why more gold labels do not mean higher OOD accuracy.}
In Table~\ref{tab:idood}, all gold has a lower mean OOD accuracy (.687) than GoA (.732), GoA+L (.736) and Split+L (.710) although it uses the most gold labels, and training on the added pairs alone has the highest (.740). A likely reason is that the shortcut usually gives the right answer on base pairs, so accurate base labels also teach the shortcut. Gold labels on the base indeed lower OOD accuracy in NLI and paraphrase (Table~\ref{tab:factorial}). The advantage over all gold is largest in paraphrase, where it also holds in balanced accuracy (Table~\ref{tab:bacc}), and absent in fact verification. It thus matters which pairs get better labels, not only how many.

\begin{table}[t]
\centering\footnotesize
\setlength{\tabcolsep}{2.2pt}
\begin{tabular}{lccc}
\toprule
Setting & sig. & $-$ reverse & $-$ uncert.\ (sig.) \\
\midrule
Main (Table~\ref{tab:cross}) & 7/7 & .036 to .208 & $-$.003 to .096 (3) \\
\midrule
Fact, three-class & 3/3 & .043 to .251 & .000 to .040 (1) \\
Para., balanced acc. & 2/2 & .196 to .256 & .094 to .098 (2) \\
Matched error rates$^\ddagger$ & 6/7 & .007 to .222 & -- \\
Ettin-32M & 7/7 & .030 to .262 & $-$.002 to .051 (3) \\
Ettin-32M, higher rate & 7/7 & .034 to .250 & .001 to .048 (4) \\
Qwen3-30B-A3B & 3/3 & .036 to .074 & $-$.005 to .014 (0) \\
Qwen3-32B$^\dagger$ & 3/3 & .040 to .113 & $-$.003 to .048 (1) \\
Few-shot Qwen-7B & 2/3 & .025 to .044 & $-$.005 to .026 (0) \\
Thinking Qwen3-8B & 2/3 & .004 to .099 & $-$.002 to .054 (1) \\
PAWS-QQP probe$^\dagger$ & 2/2 & .065 to .068 & .044 to .059 (2) \\
ANLI probe & 2/2 & .009 to .012 & .005 to .007 (0) \\
\bottomrule
\end{tabular}
\caption{GoA minus the reverse allocation and minus uncertainty allocation: range of the OOD difference over the teacher--task cells of each setting. sig.: cells where GoA is significantly higher (Welch $p<.05$, Holm within the setting); against the reverse it is higher in every cell. --: matching error rates changes only the reverse allocation. $^\dagger$: Environment A, $^\ddagger$: paraphrase in A; others: B.}
\label{tab:robust}
\end{table}

\paragraph{Robustness.}
Table~\ref{tab:robust} repeats the comparison in other settings: GoA ends above the reverse allocation in every cell. It does so significantly in every cell also with one-hot teacher labels (Table~\ref{tab:hardx}), with DistilBERT as student (Table~\ref{tab:student2}) and with a second data draw (Table~\ref{tab:redraw}). Against all gold, GoA is non-inferior in all seven cells with DistilBERT and higher in all seven with Ettin-32M (Table~\ref{tab:ettin}). With two newer teachers, Qwen3-30B-A3B and Qwen3-32B \citep{yang2025qwen3}, GoA also beats plain KD significantly in all three tasks (Tables~\ref{tab:q3moe} and~\ref{tab:strongt}). With few-shot Qwen-7B and
with Qwen3-8B in thinking mode, which generates a reasoning trace before the answer, GoA ends above plain KD in five of six cells, significantly in three (Table~\ref{tab:newteach}); in NLI with the thinking-mode teacher, whose labels already break the word-overlap shortcut, plain KD (.648 on HANS) ends significantly above GoA (.618). With these four teachers GoA is non-inferior to uncertainty allocation in all twelve cells (Table~\ref{tab:strongtost}).

\section{Conclusion and Recommendations}
\label{sec:recs}
In three English sentence-pair tasks, the OOD gain of shortcut-breaking data is partly lost through the teacher's labels on those pairs, and gold labels on the base do not recover it. We recommend:
\textbf{(i) For OOD accuracy, spend the gold labels on the shortcut-breaking pairs.} GoA significantly beat plain KD and the reverse allocation in all seven combinations and matched or beat uncertainty allocation.
\textbf{(ii) With few gold labels, let an auxiliary labeller replace the teacher on these pairs.} With 3.5k, GoA+L reached the OOD accuracy of GoA with 14k.
\textbf{(iii) If in-distribution accuracy matters too, split the gold labels over both sets.} Split+L came close to all gold in-distribution and exceeded it OOD.
\textbf{(iv) Evaluate with gold labels on an OOD probe}, not by agreement with the teacher.
\textbf{(v) Expect a smaller gain over plain KD} with few-shot teachers and none if the teacher already breaks the shortcut.

\section*{Limitations}
\begin{itemize}
\item \textbf{Knowing the shortcut.} GoA assumes that the practitioner can tell the shortcut-breaking pairs from the
base, as when such pairs are collected or generated for a known shortcut. Of our added sets only WANLI is LLM-generated, with
human revision, so pairs written by the teacher itself remain untested, as does finding such pairs automatically, e.g.
from a first model's errors \citep{liu2021just}. We also count the budget in pairs, although shortcut-breaking pairs may be
costlier for humans to label \citep{hase-etal-2024-unreasonable}.
\item \textbf{Students, teachers and tasks.} Most results are for TinyBERT-4L, a student small enough for cheap CPU
inference; the comparison with the reverse allocation and all gold was repeated with DistilBERT and Ettin-32M. Single fractions depend on the student. Most teachers label zero-shot; better prompting or stronger teachers may raise their accuracy on the added pairs and so narrow GoA's margin over plain KD, as with the few-shot and thinking-mode teachers (\S\ref{sec:cross}). We study English sentence-pair classification
with equal base and added sizes, because gold-labelled shortcut-breaking training sets with a matching probe are
available mainly for such tasks.
\item \textbf{In-distribution accuracy.} GoA is meant for OOD accuracy. In-distribution it stays at the level of plain KD (.743 against .735) and below allocations that put gold labels on the base (.796 for uncertainty allocation; Table~\ref{tab:idood}). If both matter, Split+L is the better choice. \item \textbf{Size of the location effect.} In fact verification, injected errors cost .010 to .020 more on the added pairs,
and with matched error rates GoA stays .007 to .018 above the reverse allocation; the location effect is thus smaller
there than in NLI and paraphrase.
\item \textbf{Scoring and levels.} Fractions in fact verification depend on whether NEI predictions count
(Appendix~\ref{app:fact3}), while the allocation comparisons agree under both scorings. Absolute OOD accuracies of the small students are low, as the probes target the shortcut; we therefore compare conditions of the same student on the same probe. In paraphrase the teachers judge more base pairs to differ in meaning than humans do, which can favour teacher base labels on PAWS; GoA's advantage over the reverse allocation also holds in balanced accuracy (Table~\ref{tab:robust}). 
\item \textbf{Statistics and environments.} The cells of a task share all-gold runs and controls, so the counts are not
independent tests; we report per-cell tests with Holm correction. Runs in the two computing environments differ, so
we compare conditions only within one environment.
\end{itemize}

\section*{Ethics and Broader Impact}
Distilling LLM labels into small CPU models reduces inference energy and cost and can enable on-premise use, but the
students can reproduce the teacher's errors; in 13 of the 15 teacher--task cases of Table~\ref{tab:main} they also received less of the OOD gain
of the added pairs when the teacher, rather than humans, labelled them. Practitioners should evaluate students against gold
labels on their target distribution before deployment. We use only public research datasets and publicly released models, for
research and under their licences: WANLI CC BY 4.0; ANLI CC BY-NC 4.0; VitaminC and Symmetric FEVER CC BY-SA 3.0
(Wikipedia terms where applicable); HANS MIT; PAWS free for any purpose with acknowledgement of Google; MNLI, QQP and
FEVER-NLI under the terms of their original releases; Llama~3.1 Community License; Qwen2.5 model-specific licences (Apache 2.0
for 7B and 14B, Qwen licence for 3B); Qwen3-30B-A3B-Instruct-2507, Qwen3-32B, Qwen3-8B and the vLLM inference library Apache 2.0; Ettin-32M and RoBERTa-large MIT. No personal data were collected and no annotators were employed; we used the public datasets as released and did not screen them further for personal or offensive content. All data
are English. We used generative AI for coding, experiments, and manuscript revision, including grammar checking. The authors reviewed all content and take final responsibility for it. We will release the code and, where the source licences permit redistribution, the teacher labels (subject also to the licence of the teacher model that produced them).

\bibliography{references}

\appendix
\renewcommand{\topfraction}{.95}\renewcommand{\dbltopfraction}{.95}\renewcommand{\textfraction}{.05}
\renewcommand{\floatpagefraction}{.92}\renewcommand{\dblfloatpagefraction}{.92}
\setcounter{topnumber}{6}\setcounter{dbltopnumber}{6}\setcounter{totalnumber}{8}
\section{Reproducibility: Prompts, Training, Compute}
\label{app:repro}
\paragraph{Teacher prompts.}
Every teacher receives a chat-formatted prompt (the model's own chat template, generation prompt appended) with the
system message ``You are a careful annotator.'' and one of the user messages in Table~\ref{tab:prompts}, reproduced
verbatim (\texttt{\textbraceleft$\cdot$\textbraceright}: the pair's fields). Qwen2.5 teachers use the first set, Llama-3.1
teachers (8B and 70B) the second, chosen once per task on 400 pool pairs by gold macro-F1 because letter options made
Llama collapse to one option; the candidate prompts and the selection run were not archived. NLI (MNLI base, WANLI added, NLI probes) uses the MNLI prompt; fact verification uses it
with premise = evidence and hypothesis = claim (\textsc{supports}/NEI/\textsc{refutes} as
entailment/neutral/contradiction); paraphrase (QQP base, PAWS added) uses the QQP prompt with the two texts as questions
1 and 2. We read the next-token distribution at the answer position in one forward pass (bf16, batch 16) and sum the
probabilities of the first token of each verbaliser (A/B/C; ``no'', ``No'' / ``yes'', ``Yes''; ``yes'', ``Yes'' /
``maybe'', ``Maybe'' / ``no'', ``No''), normalised over the verbalisers.
\begin{table*}[tp]
\centering\footnotesize
\begin{tabular}{>{\raggedright\arraybackslash}p{2.2cm}>{\raggedright\arraybackslash}p{6.2cm}>{\raggedright\arraybackslash}p{6.2cm}}
\toprule
Task & Qwen2.5 teachers & Llama-3.1 teachers \\
\midrule
NLI, fact verification & \texttt{Premise: \{premise\}\newline Hypothesis: \{hypothesis\}\newline \newline Does the premise entail the hypothesis?\newline Options:\newline A. entailment\newline B. neutral\newline C. contradiction\newline \newline Answer with a single letter: A, B, or C.} & \texttt{Premise: \{premise\}\newline Hypothesis: \{hypothesis\}\newline \newline If the premise is true, is the hypothesis definitely true (yes), possibly true (maybe), or definitely false (no)? Answer with one word: yes, maybe, or no.} \\
\midrule
Paraphrase (QQP base, PAWS added) & \texttt{Do the following two questions ask exactly the same thing (are they duplicates)?\newline \newline Question 1: \{question1\}\newline Question 2: \{question2\}\newline \newline Answer with a single word: yes or no.} & \texttt{Question 1: \{question1\}\newline Question 2: \{question2\}\newline \newline Are these two questions asking for the same information? Answer with one word: yes or no.} \\
\bottomrule
\end{tabular}
\caption{Verbatim user messages of the teacher prompts (system message: ``You are a careful annotator.'').}
\label{tab:prompts}
\end{table*}

\paragraph{Student training.}
Students are cross-encoders over \texttt{[CLS]}~$a$~\texttt{[SEP]}~$b$ (maximum length 128 tokens), initialised from
TinyBERT-4L (\texttt{huawei-noah/\allowbreak TinyBERT\_\allowbreak General\_\allowbreak 4L\_\allowbreak 312D}), and
trained for 8 epochs with AdamW (learning rate $2{\times}10^{-5}$; weight decay .01; batch size 32; linear schedule with
6\% warm-up) on cross-entropy against the teacher's probabilities, or against one-hot gold labels on gold-labelled
pairs. After each epoch we keep the checkpoint with the best validation macro-F1 on the 1k validation pairs of that
seed, against the labels the base carries in that condition: the teacher's argmax labels if the base has teacher labels
(plain KD, teacher base + gold added), gold labels otherwise; in the smaller-budget experiment, the label each
validation pair carries (Appendix~\ref{app:cross}). Bootstrap intervals of fractions resample seeds within each condition, with 10{,}000 resamples (5{,}000 for two-class
fact verification). Gains, differences and fractions are computed from unrounded means, so they can differ by
.001 from values recomputed from rounded table entries.

\paragraph{Rank correlations.}
For Spearman's $\rho$ over the five teachers of a task, $p$ is the share of the 120 orderings of the five outcome values
that give a $\rho$ at least as large as the observed one. The pooled test sums the three within-task $\rho$ and permutes
only within each task.

\paragraph{Compute and environments.}
Teachers were run on NVIDIA RTX A6000 GPUs (Environment A; the 70B model sharded over several GPUs) and on an NVIDIA RTX PRO
6000 Blackwell GPU (Environment B). Students were trained with transformers 4.51.3 and PyTorch 2.6.0 (Environment A) or 2.7.1
(Environment B), one GPU per run; statistics use NumPy 2.1.3, SciPy 1.15.3 and statsmodels 0.14.4. The 6,100 reported
student runs took about 783 GPU-hours (387.4 in Environment A, 395.8 in Environment B), the auxiliary labellers about 31.
Labelling took about 20 GPU-hours with Qwen3-30B-A3B, 7.5 with Qwen3-32B, 10.3 with the few-shot and 18.9 with the
thinking-mode teacher, and 2.6 for the second data draw; it was not recorded for the five main teachers. One TinyBERT-4L run
took 2.9 to 11.9 minutes in Environment B (10th to 90th percentile). TinyBERT-4L needs 3.92\,ms per pair on one CPU thread
(300 MNLI test pairs, batch 1, tokenisation included).
The labels of the five main teachers come from three machines with transformers 4.51 or 5.8; within the five-teacher NLI
experiment all students were trained in Environment A. Llama-70B put as little as .46 of its next-token probability on the
answer words in some batches; all teachers' probabilities are normalised over the answer words.

\paragraph{Release.}
We will release the code, the per-seed logs, the scripts that produce each table and figure from the logs and, where the source licences permit redistribution, the teacher labels.

\section{NLI, Paraphrase and Fact Verification: Details of \S\ref{sec:transmit}}
\label{app:transmit}\label{app:tasks}
Table~\ref{tab:gold} gives the gains and intervals behind Table~\ref{tab:main}, Table~\ref{tab:order} the
rank correlations, Table~\ref{tab:injectfull} the error injection, and Table~\ref{tab:factbal} the paraphrase effects in balanced accuracy.
\begin{table*}[tp]
\centering\footnotesize
\setlength{\tabcolsep}{4pt}
\fittab{%
\begin{tabular}{lcccccccc}
\toprule
& \multicolumn{3}{c}{NLI: HANS} & \multicolumn{2}{c}{Paraphrase: PAWS test} & \multicolumn{3}{c}{Fact: Symmetric FEVER} \\
\cmidrule(lr){2-4}\cmidrule(lr){5-6}\cmidrule(lr){7-9}
Labels & gain & fraction [95\% CI] & $p_{\text{diff}}$ & gain & fraction [95\% CI] & fraction [95\% CI] & three-class & fraction \\
\midrule
Gold & +.074\sig & 1 & -- & +.182\sig & 1 & 1 (+.096) & .594$\to$.829 & 1 (+.235) \\
\midrule
Qwen-3B & +.042\sig & .57 [.48, .67] & $<$.001 & +.115\sig & .63 [.50, .79] & .16 [.07, .24] & .726$\to$.730 & .014 \\
Qwen-7B & +.069\sig & .94 [.79, 1.14] & .544 & +.072\sig & .39 [.33, .47] & .40 [.34, .46] & .598$\to$.588 & $-$.042 \\
Qwen-14B & +.095\sig & 1.29 [1.07, 1.54] & .011 & +.108\sig & .59 [.45, .77] & .39 [.33, .44] & .681$\to$.679 & $-$.007 \\
Llama-8B & +.012\sig & .16 [.06, .26] & $<$.001 & +.137\sig & .75 [.62, .92] & .35 [.28, .42] & .760$\to$.794 & .143 \\
Llama-70B & +.078\sig & 1.06 [.82, 1.30] & .642 & +.126\sig & .69 [.56, .86] & .43 [.35, .51] & .733$\to$.762 & .123 \\
\bottomrule
\end{tabular}}
\caption{Gains and transmitted fractions behind Table~\ref{tab:main}, with 95\% seed-bootstrap intervals. \sig: gain significant (Welch $p<.05$). $p_{\text{diff}}$: gain of plain KD against the gain under gold labels in NLI ($z$-test, before Holm correction). Last two columns: Symmetric FEVER with three-class scoring, control$\to$added.}
\label{tab:gold}
\end{table*}
\begin{table}[tp]
\centering\footnotesize
\begin{tabular}{lcccc}
\toprule
& \multicolumn{2}{c}{Fraction} & \multicolumn{2}{c}{Final OOD accuracy} \\
\cmidrule(lr){2-3}\cmidrule(lr){4-5}
Task & $\rho$ & $p$ & $\rho$ & $p$ \\
\midrule
NLI & .90 & .04\sig & .90 & .04\sig \\
Paraphrase & .30 & .34 & .30 & .34 \\
Fact (two-class) & .30 & .34 & .90 & .04\sig \\
Pooled & & .048\sig & & .007\sig \\
\bottomrule
\end{tabular}
\caption{Spearman's $\rho$ between a teacher's accuracy on the added pairs and the transmitted fraction or the plain-KD
student's final OOD accuracy, over the five teachers of each task (runs of Table~\ref{tab:main}). $p$: one-sided exact
permutation test over 120 orderings; pooled: stratified permutation test of the sum of the three within-task $\rho$.
\sig: $p<.05$.}
\label{tab:order}
\end{table}

\paragraph{Teacher errors injected into all-gold training.}
\label{app:inject}
Per seed, $k$ is the smaller of the teacher's error counts on the 14k added pairs and on that seed's 14k base training pairs;
$k$ rows are drawn with a fixed random seed among the teacher's wrong rows of one set and given the teacher's most probable
label. Validation pairs keep gold labels. The kinds of injected errors differ between the sets (total-variation distance .08 to .55), but the gap is largest where this distance is smallest, in paraphrase with Qwen-7B, where 88\% of the injected errors on the added pairs and 96\% on the base
are gold paraphrases labelled non-paraphrase. In balanced accuracy, errors on the added pairs cost +.246 (Qwen-7B) and +.102
(Llama-8B) more than on the base in paraphrase (both $p<.01$).
\begin{table*}[tp]
\centering\footnotesize
\setlength{\tabcolsep}{2.5pt}
\fittab{%
\begin{tabular}{llcccccc}
\toprule
& & teacher errors & & gold $-$ & gold $-$ & base $-$ & mix \\
Task & Teacher & added / base & $k$ & inj.\ added & inj.\ base & added & TV \\
\midrule
NLI & Qwen-7B & 4,278 / 2,995--3,054 & 2995--3054 & +.013 & $-$.012 & +.025\sig & 0.41 \\
 & Llama-8B & 6,857 / 4,211--4,276 & 4211--4276 & +.034\sig & $-$.007 & +.042\sig & 0.18 \\
\midrule
Para. & Qwen-7B & 4,595 / 3,968--4,038 & 3968--4038 & +.084\sig & $-$.111\sig & +.195\sig & 0.08 \\
 & Llama-8B & 3,327 / 3,284--3,320 & 3284--3320 & +.082\sig & $-$.019 & +.101\sig & 0.51 \\
\midrule
Fact & Qwen-7B & 6,090 / 2,229--2,284 & 2229--2284 & +.017\sig & +.006 & +.010\sig & 0.27 \\
 & Llama-8B & 4,736 / 2,838--2,883 & 2838--2883 & +.035\sig & +.015 & +.020\sig & 0.45 \\
 & Llama-70B & 3,933 / 2,194--2,243 & 2194--2243 & +.024\sig & +.008 & +.016\sig & 0.55 \\
\bottomrule
\end{tabular}}
\caption{Teacher errors injected into all-gold training: teacher error counts on the added pairs and on the base training
pairs (range over seeds), $k$ (range over seeds), differences in final OOD accuracy (all gold minus each condition, and errors
on the base minus errors on the added pairs), and total-variation distance between the class mixes (gold $\times$
teacher) of the injected rows in the two sets. \sig: two-sided Welch $p<.05$, Holm over the seven cells of each column.}
\label{tab:injectfull}
\end{table*}
\begin{table}[tp]
\centering\footnotesize
\setlength{\tabcolsep}{2.5pt}
\fittab{%
\begin{tabular}{lccccc}
\toprule
& \multicolumn{2}{c}{gold labels on} & \multicolumn{3}{c}{$k$ teacher errors on} \\
\cmidrule(lr){2-3}\cmidrule(lr){4-6}
Teacher & added & base & added & base & diff. \\
\midrule
Qwen-7B & +.195\sig & $-$.061\sig & $-$.131 & +.115 & +.246\sig \\
Llama-8B & +.114\sig & $-$.083\sig & $-$.073 & +.029 & +.102\sig \\
\bottomrule
\end{tabular}}
\caption{The paraphrase rows of Table~\ref{tab:factorial} scored by balanced accuracy, which weights both classes equally. Columns as there; the changes for errors on the added pairs and on the base are not tested singly. \sig: Welch $p<.05$, Holm over the two teachers.}
\label{tab:factbal}
\end{table}

\section{Scoring and Agreement}
\label{app:fact3}\label{app:balance}
\paragraph{Three-class fact scoring.}
Table~\ref{tab:cross3} scores the fact allocations by the argmax over all three classes, where every NEI prediction counts as wrong. Fractions are
smaller there because the Llama labels on the base already remove most NEI predictions; the final-accuracy comparisons give the
same significant cells as two-class scoring.

\paragraph{Class balance.}
HANS-6k and Symmetric FEVER (706 \textsc{supports}, 710 \textsc{refutes}) are balanced; Table~\ref{tab:hansrec} gives the per-class recall on HANS.
PAWS test is not (55.4\% non-paraphrase), so Table~\ref{tab:bacc} rescores the paraphrase results with balanced accuracy. The
fractions keep their order of magnitude except for Qwen-7B, whose PAWS gain is then almost entirely a shift away from the
paraphrase class. The teachers label up to 89\% of the base pairs non-paraphrase, against 63\% under gold labels.
\begin{table*}[tp]
\centering\footnotesize
\setlength{\tabcolsep}{3pt}
\fittab{%
\begin{tabular}{lccc}
\toprule
& \multicolumn{3}{c}{HANS-6k, control $\rightarrow$ WANLI} \\
\cmidrule(lr){2-4}
Labels & accuracy & entailment recall & non-entailment recall \\
\midrule
Gold labels & .510 $\rightarrow$ .580 & .979 $\rightarrow$ .958 & .040 $\rightarrow$ .203 \\
\midrule
Qwen-3B & .528 $\rightarrow$ .575 & .933 $\rightarrow$ .826 & .122 $\rightarrow$ .324 \\
Qwen-7B & .521 $\rightarrow$ .592 & .981 $\rightarrow$ .916 & .061 $\rightarrow$ .268 \\
Qwen-14B & .522 $\rightarrow$ .606 & .978 $\rightarrow$ .926 & .065 $\rightarrow$ .286 \\
Llama-8B & .545 $\rightarrow$ .567 & .926 $\rightarrow$ .870 & .165 $\rightarrow$ .264 \\
Llama-70B & .522 $\rightarrow$ .591 & .973 $\rightarrow$ .920 & .070 $\rightarrow$ .261 \\
\bottomrule
\end{tabular}}
\caption{HANS-6k per-class recall (TinyBERT-4L, Environment A, five seeds with per-pair predictions recorded; plain KD for the
teachers; hence the gold-label accuracies differ slightly from Table~\ref{tab:main}). Predicted non-entailment rate under gold labels: .03 (control) and .12 (WANLI).}
\label{tab:hansrec}
\end{table*}
\begin{table*}[tp]
\centering\footnotesize
\setlength{\tabcolsep}{3pt}
\fittab{%
\begin{tabular}{lccc}
\toprule
& & \multicolumn{2}{c}{Fraction on PAWS test} \\
\cmidrule(lr){3-4}
Labels & predicted para.\ rate & plain acc. & balanced acc. \\
\midrule
Gold: control $\rightarrow$ PAWS & .93 $\rightarrow$ .45 & .459 $\rightarrow$ .641 & .505 $\rightarrow$ .637 \\
\midrule
Qwen-3B & .91 $\rightarrow$ .33 & .63$^\S$ & .40$^\S$ \\
Qwen-7B & .80 $\rightarrow$ .18 & .39$^\S$ & .04$^\S$ \\
Qwen-14B & .93 $\rightarrow$ .44 & .59$^\S$ & .42$^\S$ \\
Llama-8B & .97 $\rightarrow$ .66 & .75$^\S$ & .79 \\
Llama-70B & .92 $\rightarrow$ .51 & .69$^\S$ & .63 \\
\midrule
\multicolumn{4}{l}{\emph{Allocations, final accuracy: (a) GoA, (b) reverse}} \\
& & (a) $-$ (b), plain & (a) $-$ (b), balanced \\
Qwen-7B & & +.208\sig & +.256\sig \\
Llama-8B & & +.203\sig & +.196\sig \\
& & GoA $-$ unc., plain & GoA $-$ unc., balanced \\
Qwen-7B & & +.096\sig & +.094\sig \\
Llama-8B & & +.095\sig & +.098\sig \\
& & GoA $-$ all gold, plain & GoA $-$ all gold, balanced \\
Qwen-7B & & +.111\sig & +.122\sig \\
Llama-8B & & +.088\sig & +.102\sig \\
\bottomrule
\end{tabular}}
\caption{Paraphrase experiment and allocations under plain and balanced accuracy (Environment B, TinyBERT-4L, 10 seeds;
unc.: uncertainty allocation). Predicted paraphrase rate on PAWS test, control $\rightarrow$ with PAWS (true rate .446). $^\S$: shortfall significant
($z$-test, Holm over five teachers). \sig: Welch $p<.05$, Holm over the two teachers.
Gold-label gain under balanced accuracy +.132 ($p{=}1.3{\times}10^{-4}$).}
\label{tab:bacc}
\end{table*}

\paragraph{Agreement.}
Table~\ref{tab:agree} gives the agreement results of \S\ref{sec:transmit} per teacher. In NLI, agreement is averaged over HANS, CF and the three ANLI test rounds.
\begin{table*}[tp]
\centering\footnotesize
\setlength{\tabcolsep}{2.5pt}
\fittab{%
\begin{tabular}{lcccccc}
\toprule
& \multicolumn{2}{c}{NLI} & \multicolumn{2}{c}{Paraphrase (PAWS)} & \multicolumn{2}{c}{Fact (Sym.\ FEVER)} \\
\cmidrule(lr){2-3}\cmidrule(lr){4-5}\cmidrule(lr){6-7}
Teacher & agreement & accuracy & agreement & accuracy & agreement & accuracy \\
\midrule
Qwen-3B & +.010\sig & +.042\sig & +.370\sig & +.115\sig & +.026\sig & +.015\sig \\
Qwen-7B & +.022\sig & +.069\sig & +.400\sig & +.072\sig & +.026\sig & +.038\sig \\
Qwen-14B & +.038\sig & +.095\sig & +.231\sig & +.108\sig & +.024\sig & +.037\sig \\
Llama-8B & +.028\sig & +.012\sig & +.109\sig & +.137\sig & +.027\sig & +.033\sig \\
Llama-70B & +.009\sig & +.078\sig & +.149\sig & +.126\sig & +.020\sig & +.041\sig \\
\midrule
Gold labels & & +.074\sig & & +.182\sig & & +.096\sig \\
\bottomrule
\end{tabular}}
\caption{Change from control to added pairs in teacher agreement and in gold accuracy (agreement: mean over HANS, CF and ANLI r1--r3 in NLI, PAWS test, and Symmetric FEVER against the teacher's three-class label; accuracy: HANS in NLI, PAWS test, two-class
accuracy in fact verification) under plain KD (TinyBERT-4L, 10 seeds; NLI Environment A, others B). \sig: Welch
$p<.05$.}
\label{tab:agree}
\end{table*}

\section{Label Allocation: Details of \S\ref{sec:cross}}
\label{app:cross}
\begin{figure*}[tp]
\centering
\includegraphics[width=\linewidth]{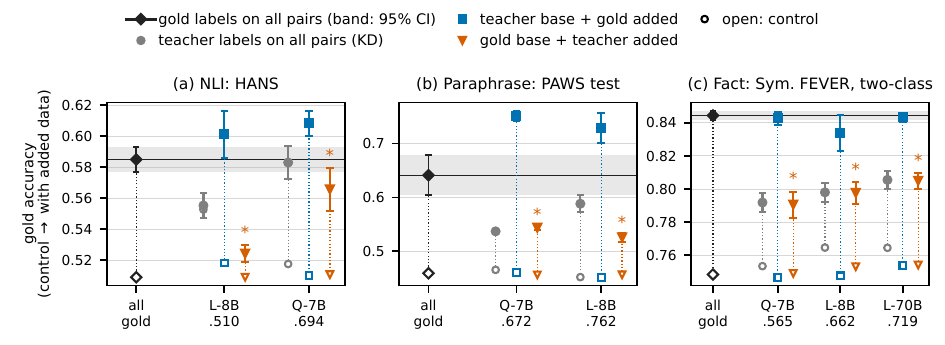}
\caption{Label allocation (TinyBERT-4L, Environment B). Per teacher (L = Llama-3.1, Q = Qwen2.5; below, its
accuracy on the added data) and label assignment: gold accuracy of the control (open marker) and with the added pairs
(filled, 95\% $t$-interval over seeds). Seeds: 10 per condition. Line and band: all-gold accuracy with the added pairs. $*$: below it, Welch $p<.05$. Scoring as in Table~\ref{tab:cross}. With gold labels on the added pairs, no crossed student is significantly
below the all-gold accuracy; with teacher labels there, all seven are below it, significantly.}
\label{fig:cross}
\end{figure*}

\paragraph{Main comparison.}
Tables~\ref{tab:crossctrl} and~\ref{tab:crossci} give the controls and fractions behind Table~\ref{tab:cross}, and Tables~\ref{tab:crossp} and~\ref{tab:ni}
and Figure~\ref{fig:cross} the tests against all gold and uncertainty allocation. Under uncertainty allocation a student receives 14.0k to 14.4k gold training labels, of which 51\% (NLI), 61 to 66\%
(paraphrase) and 63 to 69\% (fact verification) are on the added pairs. Confidence filtering was significantly above and below plain KD in one cell each.

\begin{table*}[tp]
\centering\footnotesize
\setlength{\tabcolsep}{2.2pt}
\fittab{%
\begin{tabular}{llcccc}
\toprule
& & acc & plain & teacher base & gold base \\
Probe (gold gain) & Teacher & added & KD & + gold added & + teacher added \\
\midrule
\multirow{2}{*}{\shortstack[l]{NLI, HANS\\(+.076)}} & Llama-8B & .510 & .03 & 1.10 [.91, 1.30] & .20 [.13, .27] \\
 & Qwen-7B & .694 & .86 & 1.29 [1.15, 1.46] & .73 [.56, .91] \\
\midrule
\multirow{2}{*}{\shortstack[l]{PAWS test\\(+.182)}} & Qwen-7B & .672 & .39 & 1.60 [1.37, 1.93] & .48 [.41, .58] \\
 & Llama-8B & .762 & .75 & 1.52 [1.27, 1.84] & .38 [.32, .47] \\
\midrule
\multirow{3}{*}{\shortstack[l]{Sym.\ FEVER,\\two-class (+.096)}} & Qwen-7B & .565 & .40 & 1.00 [.91, 1.11] & .43 [.34, .52] \\
 & Llama-8B & .662 & .35 & .90 [.76, 1.04] & .47 [.38, .56] \\
 & Llama-70B & .719 & .43 & .93 [.85, 1.03] & .53 [.43, .66] \\
\bottomrule
\end{tabular}}
\caption{Label allocations (Table~\ref{tab:cross}) as fractions of the all-gold gain with 95\% bootstrap intervals over
seeds (10 seeds per condition).}
\label{tab:crossci}
\end{table*}
\begin{table*}[tp]
\centering\footnotesize
\setlength{\tabcolsep}{3pt}
\fittab{%
\begin{tabular}{llcc ccc}
\toprule
& & \multicolumn{2}{c}{vs all gold: lower end / gain} & \multicolumn{3}{c}{GoA $-$ uncertainty allocation} \\
\cmidrule(lr){3-4}\cmidrule(lr){5-7}
Task & Teacher & GoA & reverse & diff. & 90\% interval & MDE \\
\midrule
NLI & Llama-8B & +.04 & $-$.90 & +.031 & [+.014, +.047] & .029 \\
 & Qwen-7B & +.19 & $-$.42 & +.025 & [+.010, +.041] & .027 \\
\midrule
Paraphrase & Qwen-7B & +.44 & $-$.70 & +.096 & [+.059, +.132] & .062 \\
 & Llama-8B & +.28 & $-$.80 & +.095 & [+.060, +.129] & .059 \\
\midrule
Fact & Qwen-7B & $-$.06 & $-$.63 & +.005 & [$-$.002, +.013]$^\dagger$ & .013 \\
 & Llama-8B & $-$.20 & $-$.55 & +.000 & [$-$.009, +.009]$^\dagger$ & .016 \\
 & Llama-70B & $-$.04 & $-$.46 & $-$.003 & [$-$.006, +.001]$^\dagger$ & .006 \\
\bottomrule
\end{tabular}}
\caption{Left: lower end of the 90\% Welch interval of (allocation $-$ all gold), divided by the all-gold gain
(NLI .076, paraphrase .182, fact verification .096); GoA: teacher base + gold added; reverse: gold base + teacher
added. Right: GoA minus uncertainty allocation in final OOD accuracy, its 90\% Welch interval and the minimum detectable
effect at 80\% power; margin a quarter of the all-gold gain (.019, .046, .024); all seven are non-inferior,
$^\dagger$: equivalent within the margin. Environment B, 10 seeds per condition.}
\label{tab:ni}
\end{table*}
\begin{table*}[tp]
\centering\footnotesize
\setlength{\tabcolsep}{2.5pt}
\fittab{%
\begin{tabular}{llccccc}
\toprule
& & (a) tb & (b) gb & & \multicolumn{2}{c}{$-$ all gold} \\
\cmidrule(lr){6-7}
Task & Teacher & final & final & (a) $-$ (b) & (a) & (b) \\
\midrule
NLI & Llama-8B & .587 & .543 & +.044\sig & +.002 & $-$.042\sig \\
 & Qwen-7B & .595 & .560 & +.035\sig & +.010 & $-$.024\sig \\
\midrule
Paraphrase & Qwen-7B & .735 & .542 & +.194\sig & +.094\sig & $-$.099\sig \\
 & Llama-8B & .641 & .548 & +.092\sig & .000 & $-$.093\sig \\
\midrule
Fact & Qwen-7B & .842 & .792 & +.050\sig & $-$.002 & $-$.052\sig \\
 & Llama-8B & .831 & .787 & +.044\sig & $-$.013 & $-$.057\sig \\
 & Llama-70B & .835 & .803 & +.032\sig & $-$.010 & $-$.042\sig \\
\bottomrule
\end{tabular}}
\caption{One-hot teacher labels with gold-label checkpoint selection in both allocations: (a) GoA, teacher base + gold added, (b) reverse,
gold base + teacher added. \sig: two-sided Welch $p<.05$ after Holm correction over the seven cells of each column.
(a) is higher in 7 of 7 cells (sign test, one-sided $p{=}.008$) and significantly in all 7.}
\label{tab:hardx}
\end{table*}
\begin{table*}[tp]
\centering\footnotesize
\setlength{\tabcolsep}{2.5pt}
\fittab{%
\begin{tabular}{llcccccc}
\toprule
& & added acc & extra & (a) tb & (b$'$) matched & (b) gb & \\
Task & Teacher & $\to$ matched & gold & final & final & final & (a) $-$ (b$'$) \\
\midrule
NLI & Llama-8B & .510 $\to$ .698 & 2.6k & .601 & .542 & .524 & +.059\sig \\
 & Qwen-7B & .694 $\to$ .784 & 1.3k & .608 & .555 & .566 & +.053\sig \\
\midrule
Fact & Qwen-7B & .565 $\to$ .838 & 3.8k & .843 & .836 & .790 & +.007 \\
 & Llama-8B & .662 $\to$ .795 & 1.9k & .834 & .819 & .798 & +.015\sig \\
 & Llama-70B & .719 $\to$ .842 & 1.7k & .843 & .825 & .805 & +.018\sig \\
\midrule
\multicolumn{8}{l}{\emph{Environment A}} \\
Para.\ & Qwen-7B & .672 $\to$ .713 & 577 & .747 & .546 & .545 & +.201\sig \\
 & Llama-8B & .762 $\to$ .764 & 23 & .754 & .532 & .529 & +.222\sig \\
\bottomrule
\end{tabular}}
\caption{Reverse allocation with matched teacher error rates (TinyBERT-4L, 10 seeds; NLI and fact: Environment B, fact verification two-class; paraphrase: Environment A, PAWS test). Added acc:
the teacher's accuracy on the added pairs before and after replacing a random subset of its wrong labels (extra gold)
by gold labels. (a) and (b) as in Table~\ref{tab:cross}. \sig: two-sided Welch $p<.05$ after Holm correction over the five Environment-B cells and over the two paraphrase cells. In paraphrase, matching leaves the reverse allocation unchanged (within .003).}
\label{tab:errmatch}
\end{table*}
\begin{table*}[tp]
\centering\footnotesize
\setlength{\tabcolsep}{3pt}
\fittab{%
\begin{tabular}{llccccccc}
\toprule
Probe & Teacher & KD & GoA & rev. & unc. & GoA$-$KD & GoA$-$rev. & GoA$-$unc. \\
\midrule
\multirow{2}{*}{\shortstack[l]{NLI\\(gold .497$\to$.544)}} & Llama-8B & .557 & .575 & .503 & .524 & +.018\sig & +.072\sig & +.051\sig \\
 & Qwen-7B & .536 & .557 & .527 & .531 & +.021\sig & +.030\sig & +.027\sig \\
\midrule
\multirow{2}{*}{\shortstack[l]{PAWS\\(gold .456$\to$.891)}} & Qwen-7B & .636 & .895 & .633 & .888 & +.259\sig & +.262\sig & +.006 \\
 & Llama-8B & .775 & .896 & .756 & .877 & +.121\sig & +.140\sig & +.019\sig \\
\midrule
\multirow{3}{*}{\shortstack[l]{Sym.\ FEVER\\(gold .693$\to$.773)}} & Qwen-7B & .742 & .781 & .736 & .778 & +.040\sig & +.046\sig & +.003 \\
 & Llama-8B & .732 & .785 & .730 & .769 & +.053\sig & +.055\sig & +.016 \\
 & Llama-70B & .742 & .778 & .740 & .781 & +.036\sig & +.038\sig & $-$.002 \\
\bottomrule
\end{tabular}}
\caption{Label allocation with Ettin-32M as student (Environment B, 10 seeds per condition, final OOD accuracy, scoring as in
Table~\ref{tab:cross}). Gold: all-gold control$\to$added. rev.: gold base + teacher added; unc.: uncertainty allocation.
GoA is above all gold in all seven cells (+.004 to +.032; significantly only in NLI with Llama-8B). \sig: two-sided Welch $p<.05$, Holm over the seven cells.}
\label{tab:ettin}
\end{table*}
\begin{table*}[tp]
\centering\footnotesize
\setlength{\tabcolsep}{3pt}
\fittab{%
\begin{tabular}{llccccccc}
\toprule
Probe & Teacher & KD & GoA & rev. & unc. & GoA$-$KD & GoA$-$rev. & GoA$-$unc. \\
\midrule
\multirow{2}{*}{NLI} & Llama-8B & .571 & .594 & .511 & .546 & +.023\sig & +.083\sig & +.048\sig \\
 & Qwen-7B & .581 & .570 & .536 & .543 & $-$.011 & +.034\sig & +.027\sig \\
\midrule
\multirow{2}{*}{PAWS} & Qwen-7B & .661 & .903 & .652 & .891 & +.242\sig & +.250\sig & +.012 \\
 & Llama-8B & .795 & .910 & .755 & .883 & +.114\sig & +.155\sig & +.026\sig \\
\midrule
\multirow{3}{*}{Sym.\ FEVER} & Qwen-7B & .755 & .796 & .745 & .793 & +.041\sig & +.051\sig & +.002 \\
 & Llama-8B & .744 & .804 & .742 & .777 & +.060\sig & +.062\sig & +.027\sig \\
 & Llama-70B & .755 & .794 & .741 & .793 & +.039\sig & +.053\sig & +.001 \\
\bottomrule
\end{tabular}}
\caption{Ettin-32M with learning rate $5{\times}10^{-5}$ (Environment B, 10 seeds, columns as in Table~\ref{tab:ettin}). \sig: two-sided Welch $p<.05$, Holm over the seven cells.}
\label{tab:ettinlr}
\end{table*}
\begin{table*}[tp]
\centering\footnotesize
\setlength{\tabcolsep}{3pt}
\fittab{%
\begin{tabular}{lccc}
\toprule
& NLI & Paraphrase & Fact (2-class) \\
\midrule
all gold, control $\to$ added & .509$\to$.585 & .459$\to$.641 & .748$\to$.844 \\
plain KD, control $\to$ added & .510$\to$.545 & .451$\to$.578 & .765$\to$.814 \\
fraction [95\% CI] & .45 [.36, .56]\sig & .70 [.55, .87]\sig & .50 [.44, .58]\sig \\
(a) GoA: teacher base + gold added & .589 & .644 & .844 \\
(b) reverse: gold base + teacher added & .530 & .570 & .808 \\
(a) $-$ (b) & +.060\sig & +.074\sig & +.036\sig \\
(a) $-$ all gold & +.005 & +.003 & .000 \\
(b) $-$ all gold & $-$.055\sig & $-$.071\sig & $-$.036\sig \\
NI (a) / NI (b) & $-$.06 / $-$.85 & $-$.23 / $-$.56 & $-$.05 / $-$.42 \\
(c) uncertainty allocation & .576 & .638 & .850 \\
(a) $-$ plain KD, added & +.045\sig & +.066\sig & +.031\sig \\
(a) $-$ (c) & +.014 & +.006 & $-$.005 \\
\bottomrule
\end{tabular}}
\caption{Qwen3-30B-A3B-Instruct-2507 as teacher (Environment B, TinyBERT-4L, 10 seeds). Fraction: \sig marks a
significant shortfall ($z$-test, Holm over the $p$-values of this teacher and of the teachers whose plain-KD runs of the task are in Environment B: four in NLI, six otherwise). (c): uncertainty allocation as in Table~\ref{tab:cross}. Differences: \sig two-sided Welch
$p<.05$ after Holm correction over the three tasks. NI: non-inferiority share as in Table~\ref{tab:ni}. Under PAWS balanced accuracy the fraction is .64 (shortfall not significant after Holm, $p{=}.10$) and (a) $-$ (b) is +.089 ($p<.001$); under three-class fact scoring they are .20 (significant) and +.056 ($p<.001$).}
\label{tab:q3moe}
\end{table*}
\begin{table}[tp]
\centering\footnotesize
\setlength{\tabcolsep}{3pt}
\begin{tabular}{llcccccc}
\toprule
Teacher & Task & acc. & KD & rev. & unc. & GoA & GoA$-$KD \\
\midrule
few-shot & NLI & .673 & .587 & .570 & .604 & .599 & +.012 \\
 & Para. & .827 & .646 & .648 & .646 & .673 & +.027 \\
 & Fact & .627 & .802 & .801 & .845 & .845 & +.043\sig \\
\midrule
thinking & NLI & .738 & .648 & .614 & .603 & .618 & $-$.029\sig \\
 & Para. & .788 & .548 & .569 & .614 & .668 & +.120\sig \\
 & Fact & .645 & .797 & .793 & .848 & .846 & +.049\sig \\
\bottomrule
\end{tabular}
\caption{Few-shot Qwen-7B and thinking-mode Qwen3-8B as teachers (final OOD accuracy, Environment B, 10 seeds). acc.: teacher accuracy on the added pairs. \sig: Welch $p<.05$, Holm over three tasks.}
\label{tab:newteach}
\end{table}
\begin{table*}[tp]
\centering\footnotesize
\setlength{\tabcolsep}{3pt}
\fittab{%
\begin{tabular}{llccccc}
\toprule
Teacher & Task & GoA & unc. & GoA$-$unc. & 90\% interval & result \\
\midrule
Qwen3-30B-A3B & NLI & .589 & .576 & +.014 & [+.004, +.023] & higher \\
 & Para. & .644 & .638 & +.006 & [$-$.045, +.058] & n.i. \\
 & Fact & .844 & .850 & $-$.005 & [$-$.010, $-$.001] & equiv. \\
\midrule
Qwen3-32B (Env.\ A) & NLI & .585 & .549 & +.036\sig & [+.028, +.045] & higher \\
 & Para. & .660 & .612 & +.048 & [$-$.003, +.099] & n.i. \\
 & Fact & .847 & .850 & $-$.003 & [$-$.007, +.002] & equiv. \\
\midrule
Qwen-7B, few-shot & NLI & .599 & .604 & $-$.005 & [$-$.018, +.007] & equiv. \\
 & Para. & .673 & .646 & +.026 & [$-$.022, +.075] & n.i. \\
 & Fact & .845 & .845 & .000 & [$-$.004, +.005] & equiv. \\
\midrule
Qwen3-8B, thinking & NLI & .618 & .603 & +.015\sig & [+.007, +.023] & higher \\
 & Para. & .668 & .614 & +.054 & [$-$.001, +.109] & n.i. \\
 & Fact & .846 & .848 & $-$.002 & [$-$.006, +.002] & equiv. \\
\bottomrule
\end{tabular}}
\caption{GoA against uncertainty allocation with the four further teachers (TinyBERT-4L, 10 seeds each; Environment B unless marked; scoring as in Table~\ref{tab:cross}). 90\% interval: unadjusted Welch interval of the difference in final OOD accuracy. n.i.: non-inferior, lower end above $-m$ ($m$ = .019, .046, .024); equiv.: whole interval within $\pm m$; higher: lower end above 0. \sig: two-sided Welch $p<.05$, Holm over the three tasks of a teacher. In paraphrase the difference detectable with 80\% power is .08 to .09.}
\label{tab:strongtost}
\end{table*}
\begin{table*}[tp]
\centering\footnotesize
\setlength{\tabcolsep}{3pt}
\fittab{%
\begin{tabular}{llcccc}
\toprule
& & \multicolumn{2}{c}{GoA $-$ reverse} & \multicolumn{2}{c}{GoA $-$ all gold} \\
\cmidrule(lr){3-4}\cmidrule(lr){5-6}
Task (all-gold gain) & Teacher & draw 1 & draw 2 & draw 1 & draw 2 \\
\midrule
NLI & Qwen-7B & +.031\sig & +.034\sig & +.020 & +.012 \\
(+.074 / +.091) & Llama-8B & +.081\sig & +.085\sig & +.024 & +.021 \\
\midrule
Paraphrase & Qwen-7B & +.202\sig & +.218\sig & +.116 & +.114 \\
(+.172 / +.190) & Llama-8B & +.224\sig & +.223\sig & +.122 & +.108 \\
\midrule
Fact, 2-class & Qwen-7B & +.050\sig & +.040\sig & $-$.004 & $-$.006 \\
(+.097 / +.094) & Llama-8B & +.045\sig & +.048\sig & $-$.010 & $-$.008 \\
\bottomrule
\end{tabular}}
\caption{Allocations on the original (draw 1) and a second, disjoint draw (draw 2) of the added and control sets
(Environment A, TinyBERT-4L, 10 seeds; final OOD accuracy, scoring as in Table~\ref{tab:cross}). \sig: two-sided Welch
$p<.05$ after Holm correction over the six cells of a draw. By the non-inferiority bound, GoA is within a quarter
of the all-gold gain of all gold in all 12 cells.}
\label{tab:redraw}
\end{table*}
\begin{table*}[tp]
\centering\footnotesize
\setlength{\tabcolsep}{3pt}
\fittab{%
\begin{tabular}{llccccccc}
\toprule
Task & Teacher & KD & unc. & strat. & rand. & GoA & GoA$-$strat. & strat.$-$unc. \\
\midrule
NLI & Qwen-7B & .589 & .598 & .602 & .579 & .603 & +.001 & +.004 \\
 & Llama-8B & .562 & .564 & .559 & .575 & .607 & +.048\sig & $-$.005 \\
Paraphrase & Qwen-7B & .533 & .659 & .625 & .565 & .747 & +.122\sig & $-$.034 \\
 & Llama-8B & .577 & .639 & .604 & .642 & .754 & +.150\sig & $-$.035 \\
Fact & Qwen-7B & .794 & .841 & .835 & .831 & .844 & +.008\sig & $-$.006 \\
 & Llama-8B & .793 & .834 & .823 & .826 & .838 & +.014\sig & $-$.011\sig \\
\bottomrule
\end{tabular}}
\caption{Source-stratified uncertainty allocation (Environment A, TinyBERT-4L, 10 seeds; scoring as in Table~\ref{tab:budget}; all gold .583, .631, .848). strat.: gold labels on the 8k least confident base-pool pairs and the 7k least confident added pairs (the sources' shares of the 30k pairs); unc.: gold on the 15k least confident pairs overall; rand.: gold on 15k random pairs; all three give 14.0k to 14.3k gold training labels on average. GoA and plain KD as in Table~\ref{tab:budget}. \sig: two-sided Welch $p<.05$, Holm over the six cells of a column.}
\label{tab:stratunc}
\end{table*}

\paragraph{Label format and teacher error rate.}
In Table~\ref{tab:hardx} all targets are one-hot and checkpoints are selected on gold labels. In
Table~\ref{tab:errmatch} the reverse allocation gets gold labels for a random subset of the teacher's wrong labels on the added
pairs, so that the teacher's accuracy there equals its accuracy on the base pool.

\paragraph{Students.}
DistilBERT (\texttt{distilbert-base-uncased}, Table~\ref{tab:student2}) and Ettin-32M (\texttt{jhu-clsp/ettin-encoder-32m},
Table~\ref{tab:ettin}) use the training settings of TinyBERT-4L; Table~\ref{tab:ettinlr} repeats Ettin-32M with learning rate
$5{\times}10^{-5}$, where plain KD ends above all gold in NLI (by .020 and .031).

\paragraph{Teachers.}
Qwen3-30B-A3B-Instruct-2507 (Table~\ref{tab:q3moe}) and Qwen3-32B in non-thinking mode (Table~\ref{tab:strongt}) label zero-shot with the
Qwen2.5 prompts and readout, from their FP8 checkpoints in transformers 4.51.3; as the RTX A6000 has no FP8 arithmetic, Qwen3-32B's FP8 layers
are dequantised to bf16. The few-shot teacher is Qwen-7B with class-balanced examples as earlier chat turns (nine in NLI and fact
verification, eight in paraphrase), drawn from training data not used elsewhere. The thinking-mode teacher is
Qwen3-8B (bf16, vLLM 0.11.2; temperature .6, top-$p$ .95, top-$k$ 20) with a budget of 1{,}024 thinking tokens, after which the
soft label is read from the label-word distribution following a fixed answer prefix (both: Table~\ref{tab:newteach}).
Table~\ref{tab:strongtost} compares GoA with uncertainty allocation for these four teachers, Table~\ref{tab:tacc} gives all teachers' accuracies.

\paragraph{Second paraphrase probe and second data draw.}
PAWS-QQP \citep{zhang-etal-2019-paws} was rebuilt from QQP (677 development and test pairs, 667 after removing one pair that occurs in our
training pools and nine duplicates; non-paraphrase .717; Table~\ref{tab:pawsqqp}). The second added and control sets (Table~\ref{tab:redraw}) are disjoint draws from the same sources; teacher accuracy on the added pairs is within .009 of the first.

\paragraph{Smaller budgets and other uses of the gold labels.}
In Table~\ref{tab:budgetfull}, uncertainty and random allocation select $k\cdot15/14$ of the 30k labelled pairs and so have $k$ gold training
labels in expectation; every allocation selects checkpoints against the label each validation pair carries (gold or the
teacher's argmax). In Table~\ref{tab:stratunc} the gold labels of uncertainty allocation are fixed per set. In Table~\ref{tab:otherfull}, GLC
estimates $C_{ij}$, the mean teacher probability of class $j$ over gold-labelled pairs of class $i$, and trains teacher-labelled pairs on
$\log(\mathrm{softmax}(z)\,C)$; DFR refits the last layer by class-balanced logistic regression on the gold added pairs; the
product of experts (PoE) adds the log-probabilities of a bias-only model (word overlap, or TF-IDF of the claim) to the logits during training.

\paragraph{Auxiliary labeller.}
\citet{balashankar-etal-2023-improving} use a classifier that also reads each counterfactual's original; our added sets have no originals, so the labeller reads only the pair itself. RoBERTa-large is fine-tuned on a seed's 14k base training pairs with
the teacher's soft labels (2 epochs) and then on the gold-labelled pairs (5 epochs; AdamW, learning rate $10^{-5}$, batch size 32, maximum
length 128, the same everywhere); its probabilities replace the teacher's on the added pairs without gold labels. In the control allocations of
Table~\ref{tab:labeller} it is trained on the gold pairs of uncertainty or random allocation instead. Fine-tuning sometimes fails, giving nearly all pairs one label. In every allocation, a labeller whose accuracy on its own gold-labelled training pairs is not more than .03
above their majority-class rate (for Split+L: that gives more than 97\% of the other added pairs the same label) is trained again from a new
initialisation, at most three times. This concerned 17 of 660 labellers (GoA+L 4, uncertainty 7, random 4, Split+L 2); two (uncertainty, 1.75k gold labels) failed again and were kept.

\paragraph{In-distribution and OOD accuracy.}
In Table~\ref{tab:tradeoff}, the student on the added pairs only is trained for 8 epochs, with checkpoints selected on 1k gold-labelled validation pairs; with
16 epochs, the training steps of the other conditions, its OOD accuracy is .610, .758 and .834 and its in-distribution accuracy .650, .562 and .751
(NLI, paraphrase, fact). Split+L splits the gold labels evenly over random base and added pairs; the labeller labels all others, also for validation.

\begin{table*}[tp]
\centering\footnotesize
\setlength{\tabcolsep}{5pt}
\fittab{%
\begin{tabular}{llcccc}
\toprule
& & acc & plain KD & teacher base + gold added & gold base + teacher added \\
Probe & Teacher & added & control$\to$final (frac.) & control$\to$final (frac.) & control$\to$final (frac.) \\
\midrule
\multirow{2}{*}{\shortstack[l]{NLI, HANS\\(all-gold .509$\to$.585)}} & Llama-8B & .510 & .553$\to$.555 (.03) & .518$\to$.601 (1.10) & .509$\to$.524 (.20) \\
 & Qwen-7B & .694 & .517$\to$.583 (.86) & .510$\to$.608 (1.29) & .511$\to$.566 (.73) \\
\midrule
\multirow{2}{*}{\shortstack[l]{PAWS test\\(all-gold .459$\to$.641)}} & Qwen-7B & .672 & .465$\to$.537 (.39) & .460$\to$.752 (1.60) & .456$\to$.543 (.48) \\
 & Llama-8B & .762 & .451$\to$.588 (.75) & .451$\to$.728 (1.52) & .456$\to$.526 (.38) \\
\midrule
\multirow{3}{*}{\shortstack[l]{Symmetric FEVER, two-class\\(all-gold .748$\to$.844)}} & Qwen-7B & .565 & .753$\to$.792 (.40) & .747$\to$.843 (1.00) & .749$\to$.790 (.43) \\
 & Llama-8B & .662 & .764$\to$.798 (.35) & .747$\to$.834 (.90) & .753$\to$.798 (.47) \\
 & Llama-70B & .719 & .764$\to$.805 (.43) & .754$\to$.843 (.93) & .754$\to$.805 (.53) \\
\bottomrule
\end{tabular}}
\caption{Label allocation in three tasks (Environment B, TinyBERT-4L): gold accuracy of the control (14k base + 14k
base-task pairs) and of the condition with the added data (14k base + 14k added pairs), with the fraction of the
all-gold gain; each control's extra pairs are labelled like the added data. Plain KD: teacher labels on all pairs in the
same environment. 10 seeds per condition (intervals in
Table~\ref{tab:crossci}; fact three-class values in Table~\ref{tab:cross3}).}
\label{tab:crossctrl}
\end{table*}
\begin{table*}[tp]
\centering\footnotesize
\setlength{\tabcolsep}{2pt}
\fittab{%
\begin{tabular}{llccccccc}
\toprule
& & acc & \multicolumn{3}{c}{teacher base + gold added} & \multicolumn{3}{c}{gold base + teacher added} \\
\cmidrule(lr){4-6}\cmidrule(lr){7-9}
Probe & Teacher & added & final & $-$ all-gold [95\% CI] & $p$ & final & $-$ all-gold [95\% CI] & $p$ \\
\midrule
\multirow{2}{*}{\shortstack[l]{NLI, HANS\\(all-gold .585)}} & Llama-8B & .510 & .601 & +.0163 [.000, +.033] & .050 & .524 & $-$.0606 [$-$.070, $-$.051] & $3{\times}10^{-10}$ \\
 & Qwen-7B & .694 & .608 & +.0234 [+.013, +.034] & $2{\times}10^{-4}$ & .566 & $-$.0191 [$-$.034, $-$.004] & .017 \\
\midrule
\multirow{2}{*}{\shortstack[l]{PAWS test\\(all-gold .641)}} & Qwen-7B & .672 & .752 & +.1109 [+.073, +.149] & $6{\times}10^{-5}$ & .543 & $-$.0976 [$-$.135, $-$.060] & $2{\times}10^{-4}$ \\
 & Llama-8B & .762 & .728 & +.0874 [+.044, +.131] & $6{\times}10^{-4}$ & .526 & $-$.1155 [$-$.153, $-$.078] & $5{\times}10^{-5}$ \\
\midrule
\multirow{3}{*}{\shortstack[l]{Symmetric FEVER,\\two-class (all-gold .844)}} & Qwen-7B & .565 & .843 & $-$.0017 [$-$.006, +.003] & .45 & .790 & $-$.0539 [$-$.062, $-$.046] & $9{\times}10^{-9}$ \\
 & Llama-8B & .662 & .834 & $-$.0105 [$-$.022, +.001] & .062 & .798 & $-$.0468 [$-$.054, $-$.040] & $3{\times}10^{-9}$ \\
 & Llama-70B & .719 & .843 & $-$.0011 [$-$.005, +.002] & .52 & .805 & $-$.0395 [$-$.045, $-$.034] & $6{\times}10^{-11}$ \\
\bottomrule
\end{tabular}}
\caption{Final accuracy of GoA and the reverse allocation against the all-gold final accuracy (Figure~\ref{fig:cross},
Table~\ref{tab:cross}): gold accuracy with the added data, difference to the all-gold student with Welch 95\% interval, and
two-sided Welch $p$ over seeds (10 seeds per condition). Teacher labels on the added data end lower in 7 of 7 cells by point
estimate and significantly in all 7, also after Holm correction over the seven cells; gold labels there are never significantly lower (3 of 7 significantly higher, also after Holm). Fact
under three-class scoring: Table~\ref{tab:cross3} (same counts).}
\label{tab:crossp}
\end{table*}
\begin{table*}[tp]
\centering\footnotesize
\setlength{\tabcolsep}{2.5pt}
\fittab{%
\begin{tabular}{llcccccccc}
\toprule
Probe & Teacher & KD frac. & (a) final & (b) final & (a) $-$ (b) & (a) $-$ all gold & (b) $-$ all gold & NI (a) & NI (b) \\
\midrule
\multirow{2}{*}{\shortstack[l]{NLI, HANS\\(all gold .508$\to$.585)}} & Llama-8B & .05 & .608 & .524 & +.084\sig & +.023\sig & $-$.061\sig & .19 & $-$.91 \\
 & Qwen-7B & 1.32 & .615 & .552 & +.062\sig & +.030\sig & $-$.033\sig & .27 & $-$.59 \\
\midrule
\multirow{2}{*}{\shortstack[l]{PAWS test\\(all gold .474$\to$.729)}} & Qwen-7B & .24 & .796 & .570 & +.226\sig & +.067\sig & $-$.159\sig & .18 & $-$.70 \\
 & Llama-8B & .84 & .798 & .614 & +.184\sig & +.069\sig & $-$.115\sig & .19 & $-$.57 \\
\midrule
\multirow{3}{*}{\shortstack[l]{Sym.\ FEVER (2-class)\\(all gold .708$\to$.805)}} & Qwen-7B & .26 & .816 & .741 & +.074\sig & +.011 & $-$.064\sig & .02 & $-$.74 \\
 & Llama-8B & .17 & .799 & .738 & +.061\sig & $-$.006 & $-$.067\sig & $-$.16 & $-$.78 \\
 & Llama-70B & .33 & .801 & .752 & +.049\sig & $-$.004 & $-$.053\sig & $-$.14 & $-$.63 \\
\bottomrule
\end{tabular}}
\caption{Label allocation with DistilBERT as student (Environment A, 10 seeds per condition, scoring as in Table~\ref{tab:cross}). KD frac.: plain-KD fraction of the all-gold gain. (a): GoA, teacher base + gold added; (b): reverse, gold base + teacher added. \sig: two-sided Welch $p<.05$ after Holm correction over seven cells. NI: lower end of the 90\% Welch interval of the difference to all gold, as a share of the all-gold gain (non-inferior if above $-.25$, i.e.\ lower end above $-m$). The plain-KD shortfall ($z$-test as in Table~\ref{tab:main}, Holm over the teachers of a task) is significant in all cells except Qwen-7B in NLI, where plain KD exceeds the gold-label gain.}
\label{tab:student2}
\end{table*}
\begin{table*}[tp]
\centering\footnotesize
\setlength{\tabcolsep}{1.6pt}
\fittab{%
\begin{tabular}{lcccccccccccccc}
\toprule
& \multicolumn{2}{c}{all gold} & \multicolumn{2}{c}{no gold labels} & \multicolumn{3}{c}{14k gold labels (fraction of all-gold gain)} & \multicolumn{4}{c}{GoA minus} & \multicolumn{3}{c}{$k$ teacher errors on} \\
\cmidrule(lr){2-3}\cmidrule(lr){4-5}\cmidrule(lr){6-8}\cmidrule(lr){9-12}\cmidrule(lr){13-15}
Probe and scoring & control & added & plain KD & filter & reverse & unc. & \textbf{GoA} & plain KD & reverse & unc. & all gold & added & base & diff. \\
\midrule
NLI: HANS & .509 & .583 & .518 (.12) & .511 & .513 (.05) & .549 & \textbf{.585} (1.03) & +.067\sig & +.072\sig & +.036\sig & +.002 & .528 & .583 & +.055\sig \\
Para.: PAWS test & .459 & .631 & .557 (.60) & .554 & .547 (.51) & .612 & \textbf{.660} (1.20) & +.103\sig & +.113\sig & +.048 & +.029 & .562 & .608 & +.045 \\
Fact: Sym.\ FEVER & .751 & .848 & .815 (.48) & .801 & .807 (.58) & \textbf{.850} & .847 (.81) & +.033\sig & +.040\sig & $-$.003 & $-$.001 & .832 & .844 & +.012\sig \\
\midrule
PAWS-QQP, bal.\ acc. & .492 & .511 & .510 (.78) & .508 & .503 (.58) & .508 & \textbf{.525} (1.56) & +.015\sig & +.022\sig & +.017\sig & +.014 & .506 & .513 & +.007 \\
\bottomrule
\end{tabular}}
\caption{Qwen3-32B as teacher (Environment A, TinyBERT-4L, 10 seeds per condition). Columns as in Table~\ref{tab:cross}; this experiment ran only the plain-KD and all-gold
controls, so fractions of plain KD and GoA are over the plain-KD control (.509, .454, .768; PAWS-QQP .495), of the
reverse allocation over the all-gold control. Plain-KD fractions,
95\% bootstrap intervals: NLI [.06, .19], paraphrase [.42, .81], fact [.41, .55], each a significant shortfall ($z$-test, $p<.01$).
GoA minus confidence filtering: +.074, +.106, +.046, all significant. \sig: two-sided Welch $p<.05$, Holm over the
three tasks (PAWS-QQP row: uncorrected, one cell). All gold: NLI and fact as in Table~\ref{tab:injectfull}, paraphrase as in Table~\ref{tab:pawsqqp}.}
\label{tab:strongt}
\end{table*}
\begin{table*}[tp]
\centering\footnotesize
\setlength{\tabcolsep}{2.5pt}
\fittab{%
\begin{tabular}{lcccccccccccc}
\toprule
& \multicolumn{4}{c}{NLI} & \multicolumn{4}{c}{Paraphrase} & \multicolumn{4}{c}{Fact verification} \\
\cmidrule(lr){2-5}\cmidrule(lr){6-9}\cmidrule(lr){10-13}
Teacher & base & added & control & HANS & base & added & control & PAWS test & base & added & control & Sym.\ FEVER \\
\midrule
Qwen-3B & .772 & .532 & .767 & .767 & .714 & .739 & .717 & .733 & .792 & .596 & .797 & .770 \\
Qwen-7B & .784 & .694 & .779 & .844 & .713 & .672 & .715 & .679 & .838 & .565 & .838 & .859 \\
Qwen-14B & .839 & .696 & .840 & .870 & .752 & .811 & .754 & .814 & .846 & .620 & .848 & .789 \\
Llama-8B & .698 & .510 & .697 & .637 & .764 & .762 & .768 & .772 & .795 & .662 & .802 & .775 \\
Llama-70B & .792 & .664 & .791 & .813 & .804 & .793 & .807 & .795 & .842 & .719 & .845 & .808 \\
\midrule
Qwen3-30B-A3B & .807 & .600 & .802 & .741 & .774 & .795 & .781 & .810 & .846 & .758 & .856 & .859 \\
Qwen-7B, few-shot & .848 & .673 & .844 & .849 & .809 & .827 & .814 & .835 & .849 & .627 & .851 & .835 \\
Qwen3-8B, thinking & .800 & .738 & -- & -- & .748 & .788 & -- & -- & .859 & .645 & -- & -- \\
\bottomrule
\end{tabular}}
\caption{Teacher accuracy (most probable label vs gold) on the base pool (16k pairs of MNLI, QQP and FEVER-NLI), the 14k added pairs (WANLI, PAWS-Wiki, VitaminC), the 14k control pairs and the probes. HANS: HANS-6k, entailment vs non-entailment; Symmetric FEVER: two-class, \textsc{supports} vs \textsc{refutes}. Majority class on the added pairs: .475, .561, .499. --: not labelled by this teacher.}
\label{tab:tacc}
\end{table*}
\begin{table*}[tp]
\centering\footnotesize
\setlength{\tabcolsep}{1.6pt}
\fittab{%
\begin{tabular}{lcccccccccccccc}
\toprule
& & & & & & \multicolumn{5}{c}{GoA minus} & \multicolumn{3}{c}{$k$ teacher errors on} \\
\cmidrule(lr){7-11}\cmidrule(lr){12-14}
Teacher & KD control & plain KD & filter & reverse & unc. & \textbf{GoA} & plain KD & filter & reverse & unc. & all gold & added & base & diff. \\
\midrule
\multicolumn{15}{l}{\emph{accuracy; all gold .283$\to$.318 (+.035, $p{=}.002$)}} \\
Qwen-7B & .371 & .409 & .383 & .296 & .311 & \textbf{.497} & +.088\sig & +.114\sig & +.201\sig & +.186\sig & +.179\sig & .300 & .476 & +.177\sig \\
Llama-8B & .285 & .330 & .298 & .307 & .305 & \textbf{.412} & +.082\sig & +.114\sig & +.105\sig & +.107\sig & +.094\sig & .324 & .339 & +.015 \\
\midrule
\multicolumn{15}{l}{\emph{balanced accuracy; all gold .492$\to$.511 (+.019, $p{=}.001$)}} \\
Qwen-7B & .458 & .465 & .464 & .488 & .512 & \textbf{.556} & +.091\sig & +.093\sig & +.068\sig & +.044\sig & +.045\sig & .494 & .559 & +.065\sig \\
Llama-8B & .491 & .511 & .494 & .504 & .510 & \textbf{.569} & +.058\sig & +.075\sig & +.065\sig & +.059\sig & +.058\sig & .509 & .532 & +.023\sig \\
\bottomrule
\end{tabular}}
\caption{Allocations scored on PAWS-QQP (Environment A, TinyBERT-4L, 10 seeds; final accuracy with the added pairs).
Conditions as in Table~\ref{tab:cross}; KD control: plain KD on the control set. Uncertainty allocation selects checkpoints on gold
labels for all validation pairs, as in Table~\ref{tab:cross}. Fractions of the all-gold gain (+.019), for Qwen-7B and Llama-8B:
reverse $-$.19 and .63, GoA 5.15 and 4.07. \sig: two-sided Welch $p<.05$, Holm over the two teachers.}
\label{tab:pawsqqp}
\end{table*}
\begin{table*}[tp]
\centering\footnotesize
\setlength{\tabcolsep}{2pt}
\fittab{%
\begin{tabular}{llc cccc cccc cccc ccc}
\toprule
& & KD & \multicolumn{4}{c}{1.75k gold labels} & \multicolumn{4}{c}{3.5k} & \multicolumn{4}{c}{7k} & \multicolumn{3}{c}{14k / 28k} \\
\cmidrule(lr){4-7}\cmidrule(lr){8-11}\cmidrule(lr){12-15}\cmidrule(lr){16-18}
Task & Teacher & 0 & GoA & GoA-c & unc. & rand. & GoA & GoA-c & unc. & rand. & GoA & GoA-c & unc. & rand. & GoA & unc. & all gold \\
\midrule
\multirow{2}{*}{NLI} & Qwen-7B & .589 & .595 & .596 & .589 & .591 & .598 & .586 & .585 & .584 & .600 & .614 & .587 & .591 & .603 & .598 & \multirow{2}{*}{.583} \\
 & Llama-8B & .562 & .563 & .569 & .552 & .561 & .575 & .573 & .567 & .559 & .589 & .585 & .559 & .562 & .607 & .564 & \\
\midrule
\multirow{2}{*}{Paraphrase} & Qwen-7B & .533 & .529 & .528 & .529 & .532 & .542 & .532 & .528 & .534 & .547 & .642 & .550 & .542 & .747 & .659 & \multirow{2}{*}{.631} \\
 & Llama-8B & .577 & .602 & .615 & .597 & .594 & .627 & .647 & .582 & .583 & .688 & .701 & .589 & .594 & .754 & .639 & \\
\midrule
\multirow{2}{*}{Fact} & Qwen-7B & .794 & .808 & .810 & .805 & .799 & .820 & .822 & .814 & .803 & .835 & .836 & .821 & .816 & .844 & .841 & \multirow{2}{*}{.848} \\
 & Llama-8B & .793 & .808 & .807 & .800 & .802 & .817 & .812 & .810 & .805 & .829 & .822 & .818 & .812 & .838 & .834 & \\
\bottomrule
\end{tabular}}
\caption{Final OOD accuracy by gold budget per teacher (TinyBERT-4L, Environment A, 10 seeds; original draw). GoA:
gold labels on random added pairs; GoA-c: on the added pairs with the lowest teacher confidence; unc.: on the least
confident pairs of base pool and added pairs; rand.: on random pairs of both. Teacher soft labels on all other pairs.}
\label{tab:budgetfull}
\end{table*}
\begin{table*}[tp]
\centering\footnotesize
\setlength{\tabcolsep}{1.6pt}
\fittab{%
\begin{tabular}{lllccccccccc}
\toprule
& & & label accuracy & GoA & \multicolumn{3}{c}{with the auxiliary labeller} & \multicolumn{4}{c}{GoA+L minus} \\
\cmidrule(lr){6-8}\cmidrule(lr){9-12}
Task & Teacher & gold & teacher / lab. & random & unc. & random & GoA+L & rand.\ GoA & unc. & random & GoA, 14k \\
\midrule
NLI & Qwen-7B & 1.75k & .694 / .700 & .595 & .590 & .593 & .604 & +.010 & +.014 & +.011 & +.002$^\dagger$ \\
 &  & 3.5k & .694 / .708 & .598 & .601 & .599 & .615 & +.017\sig & +.014 & +.016 & +.013$^\dagger$ \\
 &  & 7k & .695 / .718 & .600 & .598 & .598 & .611 & +.012 & +.014 & +.014 & +.009$^\dagger$ \\
 & Llama-8B & 1.75k & .510 / .695 & .563 & .594 & .593 & .602 & +.039\sig & +.009 & +.010 & $-$.005 \\
 &  & 3.5k & .510 / .707 & .575 & .593 & .602 & .619 & +.044\sig & +.026\sig & +.017\sig & +.012$^\dagger$ \\
 &  & 7k & .511 / .718 & .589 & .591 & .605 & .610 & +.021 & +.019 & +.005 & +.003$^\dagger$ \\
\midrule
Para. & Qwen-7B & 1.75k & .673 / .884 & .529 & .452 & .706 & .753 & +.225\sig & +.301\sig & +.047\sig & +.006$^\dagger$ \\
 &  & 3.5k & .673 / .923 & .542 & .515 & .736 & .760 & +.218\sig & +.244\sig & +.024 & +.013$^\dagger$ \\
 &  & 7k & .670 / .941 & .547 & .637 & .730 & .752 & +.205\sig & +.115\sig & +.022 & +.005$^\dagger$ \\
 & Llama-8B & 1.75k & .762 / .883 & .602 & .671 & .704 & .747 & +.145\sig & +.076\sig & +.043\sig & $-$.007$^\dagger$ \\
 &  & 3.5k & .762 / .923 & .627 & .731 & .724 & .743 & +.116\sig & +.012 & +.019 & $-$.011$^\dagger$ \\
 &  & 7k & .761 / .941 & .688 & .721 & .731 & .730 & +.042 & +.010 & $-$.000 & $-$.023 \\
\midrule
Fact & Qwen-7B & 1.75k & .565 / .758 & .808 & .797 & .820 & .830 & +.022 & +.032 & +.010 & $-$.014 \\
 &  & 3.5k & .566 / .802 & .820 & .837 & .838 & .842 & +.022\sig & +.004 & +.004 & $-$.002$^\dagger$ \\
 &  & 7k & .565 / .839 & .835 & .847 & .845 & .845 & +.010\sig & $-$.002 & $-$.001 & +.001$^\dagger$ \\
 & Llama-8B & 1.75k & .663 / .790 & .808 & .811 & .818 & .825 & +.018\sig & +.014 & +.008 & $-$.012$^\dagger$ \\
 &  & 3.5k & .664 / .823 & .817 & .828 & .832 & .837 & +.020\sig & +.009 & +.005 & $-$.001$^\dagger$ \\
 &  & 7k & .664 / .847 & .829 & .834 & .831 & .832 & +.003 & $-$.001 & +.001 & $-$.005$^\dagger$ \\
\midrule
Mean &  & 1.75k &  &  &  &  &  & +.076\sig & +.074\sig & +.022\sig &  \\
 &  & 3.5k &  &  &  &  &  & +.073\sig & +.052\sig & +.014\sig &  \\
 &  & 7k &  &  &  &  &  & +.049\sig & +.026\sig & +.007 &  \\
\bottomrule
\end{tabular}}
\caption{Auxiliary labeller at small gold budgets (Environment A, TinyBERT-4L, 10 seeds; scoring as in Table~\ref{tab:budget}). Label acc.: accuracy on the added pairs without gold labels under GoA. unc.\ and random: the same labeller with the budget placed by uncertainty or random allocation over base pool and added pairs. \sig: two-sided Welch $p<.05$, Holm over the six cells of a budget. Mean: average of the six differences, Welch--Satterthwaite $t$-test, Holm over the three budgets (95\% intervals against random allocation: [+.014, +.029], [+.005, +.023], [$-$.006, +.019]). $^\dagger$: non-inferior to GoA with 14k gold labels at the margin $m$ of \S\ref{sec:setup}; none of these differences is significant.}
\label{tab:labeller}
\end{table*}
\begin{table}[tp]
\centering\footnotesize
\setlength{\tabcolsep}{4pt}
\fittab{\begin{tabular}{lccc}
\toprule
Labels & MNLI & QQP & FEVER-NLI \\
\midrule
Gold labels & $-$.014\sig & $-$.027\sig & $-$.017\sig \\
\midrule
Qwen-3B & $-$.009\sig & $-$.002 & $-$.007\sig \\
Qwen-7B & $-$.015\sig & $-$.006 & $-$.001 \\
Qwen-14B & $-$.012\sig & $-$.003 & $-$.007\sig \\
Llama-8B & $-$.035\sig & $-$.016\sig & $-$.010\sig \\
Llama-70B & $-$.014\sig & $-$.009\sig & $-$.011\sig \\
\bottomrule
\end{tabular}}
\caption{In-distribution test accuracy, added pairs minus control (TinyBERT-4L, 10 seeds; MNLI Environment A, others
B). Gold-label controls: MNLI .783, QQP .836, FEVER-NLI .848. \sig: Welch $p<.05$.}
\label{tab:id}
\end{table}
\begin{table*}[tp]
\centering\footnotesize
\setlength{\tabcolsep}{1.6pt}
\fittab{%
\begin{tabular}{llcccccccccccc}
\toprule
& & \multicolumn{9}{c}{accuracy (gold labels: 0, 14k, 14k, 14k, 14k, 3.5k, 3.5k, 7k, 28k)} & GoA & \multicolumn{2}{c}{Split+L (3.5k) minus} \\
\cmidrule(lr){3-11}\cmidrule(lr){13-14}
Task & Teacher & plain KD & added only & GoA & reverse & unc. & GoA+L & Split+L & Split+L, 7k & all gold & $-$ unc. & unc. & all gold \\
\midrule
\multicolumn{14}{l}{\emph{in-distribution accuracy}} \\
NLI & Qwen-7B & .735 & .650 & .740 & .769 & .773 & .739 & .762 & .765 & .769 & $-$.032\sig & $-$.011\sig & $-$.007\sig \\
 & Llama-8B & .655 & .650 & .688 & .766 & .760 & .696 & .762 & .763 & .769 & $-$.072\sig & +.002 & $-$.007 \\
Para. & Qwen-7B & .686 & .554 & .690 & .802 & .796 & .689 & .794 & .799 & .804 & $-$.106\sig & $-$.001 & $-$.010 \\
 & Llama-8B & .745 & .554 & .755 & .804 & .795 & .752 & .789 & .794 & .804 & $-$.040\sig & $-$.006 & $-$.015\sig \\
Fact & Qwen-7B & .820 & .754 & .809 & .837 & .835 & .809 & .833 & .834 & .831 & $-$.026\sig & $-$.001 & +.003 \\
 & Llama-8B & .771 & .754 & .773 & .840 & .816 & .775 & .836 & .836 & .831 & $-$.043\sig & +.020\sig & +.005 \\
Mean &  & .735 & .653 & .743 & .803 & .796 & .743 & .796 & .799 & .801 & $-$.053\sig & +.000 & $-$.005\sig \\
\midrule
\multicolumn{14}{l}{\emph{OOD accuracy}} \\
NLI & Qwen-7B & .589 & .636 & .603 & .572 & .598 & .615 & .595 & .598 & .583 & +.005 & $-$.002 & +.012 \\
 & Llama-8B & .562 & .636 & .607 & .526 & .564 & .619 & .603 & .598 & .583 & +.043\sig & +.039\sig & +.020\sig \\
Para. & Qwen-7B & .533 & .749 & .747 & .545 & .659 & .760 & .694 & .654 & .631 & +.088\sig & +.034 & +.062 \\
 & Llama-8B & .577 & .749 & .754 & .529 & .639 & .743 & .687 & .620 & .631 & +.114\sig & +.047 & +.055 \\
Fact & Qwen-7B & .794 & .837 & .844 & .793 & .841 & .842 & .836 & .846 & .848 & +.002 & $-$.006 & $-$.012 \\
 & Llama-8B & .793 & .837 & .838 & .792 & .834 & .837 & .845 & .847 & .848 & +.003 & +.010\sig & $-$.003 \\
Mean &  & .641 & .740 & .732 & .626 & .689 & .736 & .710 & .694 & .687 & +.043\sig & +.021\sig & +.022\sig \\
\bottomrule
\end{tabular}}
\caption{In-distribution and OOD accuracy of every condition (Environment A, TinyBERT-4L, 10 seeds; OOD scoring as in Table~\ref{tab:budget}). Added only and all gold do not depend on the teacher. \sig: two-sided Welch $p<.05$, Holm over the six cells of a comparison. Mean: average over the six cells, Welch--Satterthwaite $t$-test, Holm over nine comparisons of averages per accuracy.}
\label{tab:tradeoff}
\end{table*}
\begin{table*}[tp]
\centering\footnotesize
\setlength{\tabcolsep}{5pt}
\fittab{%
\begin{tabular}{llcccc}
\toprule
Teacher (acc.\ added) & Labels & control$\to$final & fraction [95\% CI] & $-$ all gold [95\% CI] & $p$ \\
\midrule
Qwen-7B (.565) & plain KD & .598$\to$.588 & \mi.04 & -- & -- \\
 & GoA & .607$\to$.830 & .95 [.87, 1.02] & +.0008 [$-$.004, +.005] & .70 \\
 & reverse & .598$\to$.579 & \mi.08 [\mi.19, .00] & $-$.2499 [$-$.275, $-$.225] & $2{\times}10^{-9}$ \\
\midrule
Llama-8B (.662) & plain KD & .760$\to$.794 & .14 & -- & -- \\
 & GoA & .705$\to$.826 & .52 [.45, .58] & $-$.0031 [$-$.017, +.011] & .63 \\
 & reverse & .691$\to$.783 & .39 [.34, .44] & $-$.0456 [$-$.053, $-$.039] & $5{\times}10^{-10}$ \\
\midrule
Llama-70B (.719) & plain KD & .733$\to$.762 & .12 & -- & -- \\
 & GoA & .677$\to$.830 & .65 [.59, .71] & +.0012 [$-$.005, +.007] & .69 \\
 & reverse & .664$\to$.756 & .39 [.32, .48] & $-$.0730 [$-$.081, $-$.065] & $2{\times}10^{-11}$ \\
\bottomrule
\end{tabular}}
\caption{Fact allocations under three-class scoring (all-gold .594$\to$.829, gain +.235; 10 seeds; Welch
tests of the final accuracy against the all-gold final accuracy). GoA receives .95 of the gain for
Qwen-7B but .52 and .65 for the two Llama teachers, whereas the final-accuracy reading is the same as under two-class
scoring (Table~\ref{tab:crossp}).}
\label{tab:cross3}
\end{table*}

\end{document}